\documentclass{vast}

\tcolorboxenvironment{lstlisting}{vastcode}

\usepackage[capitalise]{cleveref}
\crefname{section}{Sec.}{Secs.}
\Crefname{section}{Sec.}{Secs.}
\crefname{appendix}{App.}{Apps.}
\Crefname{appendix}{App.}{Apps.}
\crefname{figure}{Fig.}{Figs.}
\Crefname{figure}{Fig.}{Figs.}
\crefname{table}{Tab.}{Tabs.}
\Crefname{table}{Tab.}{Tabs.}
\crefname{equation}{Eq.}{Eqs.}
\Crefname{equation}{Eq.}{Eqs.}

\newfontfamily\envface{fonts/DejaVuSans.ttf}[NFSSFamily=EdenEnvelope]
\newcommand\envmark{\raisebox{0.28ex}{\envface\char"2709}}

\title{EdenLive: Real-Time Generative Rendering
from Any Visual Reference}
\author[1,*]{Zehuan Huang}
\author[1,*]{Tian-Xing Xu}
\author[1,*]{Chunli Peng}
\author[1,*]{Cheng Zhang}
\author[1,\dagger]{Zeyi Zheng}
\author[1,\dagger]{Yifei Song}
\author[1,\dagger]{Zekai Gu}
\author[1]{Zhipeng Yu}
\author[1,\ddagger]{Peng Wang}
\author[1,\envmark]{Yan-Pei Cao}
\affiliation[1]{VAST}
\contribution[*]{Equal contribution}
\contribution[\dagger]{Intern at VAST}
\contribution[\ddagger]{Project lead}
\contribution[\envmark]{Corresponding author}
\correspondence{Yan-Pei Cao \email{caoyanpei@gmail.com}}
\metadata[Project]{\url{https://vast-eden.ai/?p=edenlive}}
\metadata[Code]{\url{https://github.com/VAST-AI-Research/EdenLive}}
\metadata[Weights]{\url{https://huggingface.co/VAST-AI/EdenLive}}
\date{October 2026}
\shorttitle{EdenLive: Real-Time Generative Rendering}

\makeatletter
\patchcmd\vast@maketitle@grid{\vast@fs{26}{29}}{\vast@fs{25}{28}}{}{}
\patchcmd\vast@maketitle@grid{\vspace{15mm}}{\vspace{5mm}}{}{}
\patchcmd\vast@maketitle@grid{\vspace{9mm}}{\vspace{5mm}}{}{}
\makeatother

\begin{document}
\maketitle


\begin{figure}[H]
  \centering
  \includegraphics[width=\linewidth]{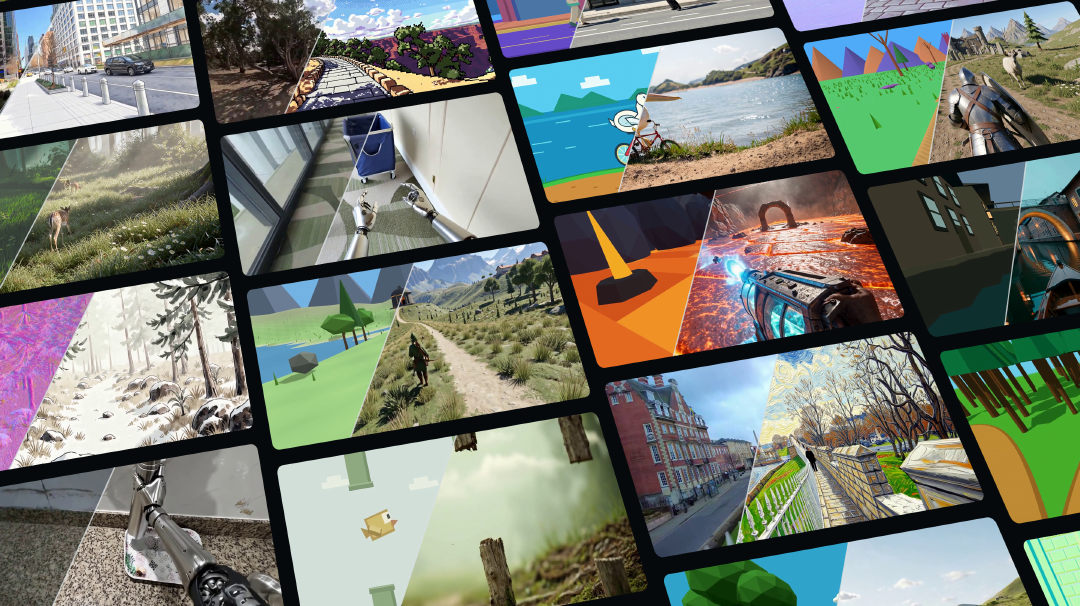}
  \captionof{figure}{\textbf{Real-time generative rendering from diverse visual references.}
    Each tile pairs a reference (left) with the generated frame at the same
    timestamp (right). Examples include game and 2D proxies, normal maps,
    scene previews, video restyling, and embodied scenes. All outputs use
    the EdenLive 5B model.}
  \label{fig:teaser}
\end{figure}

\clearpage
\abstract{
We present EdenLive, a real-time generative video renderer for interactive applications in the Project Eden series\footnote{\url{https://www.tripo3d.ai/research/project-eden}}.
EdenLive continuously renders enhanced and stylized video from reference videos of different geometric granularities that range from proxy videos, namely simplified renderings produced by a coding agent or a game engine, to directly recorded videos, with a target first frame and a text prompt as input to guide the appearance.
This design conveys the world state to the model through the reference video and thereby decouples its interaction-induced evolution from visual rendering: the upstream code or engine maintains the game logic and world state explicitly and precisely, whereas EdenLive renders reference video into detailed visual output.
This separation enables the world state to be inspected, modified, and tested directly, and interaction can extend to any quantity exposed by the upstream program.
It also relieves the neural model from learning both state transitions and appearance, allowing the limited model capacity available for real-time deployment to concentrate on visual synthesis.
To handle references for diverse rendering scenarios, we employ a vision encoder that maps them into a shared feature space despite their differences in geometric granularity and appearance, and condition the video generation model on these features, which mitigates leakage of the reference appearance into the generated video.
To enable streaming generation, we distill the generator into a few-step chunk-wise autoregressive model and deploy it in a serving system that pipelines program simulation, reference encoding, and generation with a one-chunk lookahead, so that the system presents the generated video in real time and responds to user interaction.
Experiments on short- and long-horizon generation show that EdenLive achieves good reference control and visual quality, while generating 720P videos in real time at over 24 FPS on a single GPU.
}
\clearpage
\section{Introduction}
\label{sec:introduction}

World models characterize how an environment evolves in response to actions and events~\citep{ha2018worldmodels,hafner2023dreamerv3}, a capability that underpins simulation for autonomous driving~\citep{hu2023gaia1,nvidia2026omnidreams}, embodied intelligence~\citep{yang2024unisim,bar2025nwm}, and interactive games~\citep{valevski2024gamengen,che2025gamegenx}. Two properties are central in these settings: interactivity, since a player or an agent chooses its next action on the basis of its current observation, and low latency, since each observation must follow the corresponding action quickly enough to sustain closed-loop interaction. Video-based world models have recently advanced rapidly in both respects by leveraging the generative priors of large pretrained video models~\citep{yang2025cogvideox,wan2025wan,minimax2026h3}: starting from latent-action and action-conditioned models~\citep{bruce2024genie,alonso2024diamond,valevski2024gamengen}, recent methods synthesize environments that users explore through keyboard, mouse, and camera inputs~\citep{li2025gamecraft,he2025matrix,wang2026matrixgame3,sun2025worldplay,huang2026solarwm,robbyant2026lingbotworld,jiang2026abot}, alter through text-triggered events~\citep{parkerholder2025genie3,gao2026lingbotworld2,dreamxteam2026dreamxworld}, and revisit with the help of meory mechanisms~\citep{xiao2026worldmem,qian2026matrixgame35,xu2026ucm}, while achieving increasingly photorealistic visual quality.

These models, however, learn the evolution of the world state jointly with its visual appearance in a single generative network, which predicts each new observation from the generated history and the current input. The state of an interactive world is complex and heterogeneous, spanning entity positions and attributes, numerical quantities such as health and score, objects outside the current view, and the rules that determine how each action takes effect. Scaling model parameters and training data can improve how well such state is captured implicitly, but the same network must then devote its capacity to both dynamics and appearance, which is in tension with the computational budget permitted by real-time deployment. Moreover, the state is held only implicitly in the latent context and the generated frames, so it cannot be directly inspected, edited, or verified~\citep{meng2026marionette,huang2026programmableworldmodel}, and control remains largely confined to actions, camera trajectories, and text prompts rather than extending to individual entities and their interaction rules.

To address this limitation, in Project Eden~\citep{vast2026projecteden} we proposed to decouple the evolution of the world state from its visual rendering.
An evolving structured state persists over time, is updated by actions, and can be queried from different viewpoints. A state-to-observation interface converts this state into camera-conditioned constraints that expose its local semantics and geometry. And a generative renderer maps these state-derived constraints to high-fidelity visual output.
In this work, we instantiate this principle with EdenLive.
Upstream code or an engine maintains and advances the world state by executing the game logic and interaction mechanisms. The engine renders each updated state into a temporally aligned video stream. Then a reference-conditioned, real-time generative renderer, which is trained starting from pretrained video diffusion models~\citep{wan2025wan}, follows the scene layout, camera motion, and dynamics conveyed by this video stream while synthesizing detailed visual output.
Compared with modeling state evolution and appearance jointly in pixels, this separation keeps the game logic, interaction mechanisms, and world state explicit and precise: they can be inspected, modified, and tested directly, and interaction can extend to any quantity exposed by the upstream program. It also relieves the neural model from learning both state transitions and appearance, allowing the limited model capacity available for real-time deployment to concentrate on visual synthesis.

We refer to the conditioning video supplied to the renderer as a \emph{reference video}, which is either a \emph{proxy video}, namely a simplified rendering produced by a coding agent, a game engine, or a workbench that captures scene layout, camera motion and coarse dynamics, or a recorded video that is used directly as the reference. This formulation leads to a question: \emph{can a single renderer accept reference videos from diverse upstream sources, ranging from proxies of 2D and 3D games to recorded footage, and render them in real time?} Answering this question requires the renderer to recover layout and motion from references of widely varying geometry and appearance without copying unwanted reference appearance, learn despite the limited availability of paired reference--target videos, and generate causally and continuously within a real-time latency budget.

To address these challenges, We present \textbf{EdenLive}, a real-time generative video renderer that conditions on a reference video, a target first frame, and a text prompt.
To handle heterogeneous references, we condition the generator on dense features rather than on reference pixels, extracted by a vision encoder that we fine-tune on reference--target image pairs to map reference videos that differ in appearance and geometric granularity but share layout and motion into a shared feature space. Conditioning on this feature space eases the learning of the generator and mitigates the degradation of its output toward the appearance of the reference video.
Furthermore, the same feature space allows unpaired videos to serve as self-paired training data, in which the generator is conditioned on features extracted from an appearance-perturbed copy of the target video itself.
To enable streaming generation, we distill the generator into a few-step model that performs chunkwise autoregressive inference over a bounded attention cache, so that each chunk depends only on the current reference frames and the retained history.
Finally, our serving system overlaps upstream simulation and neural rendering, and streams the decoded frames to the user.

Our contributions are threefold:
\begin{itemize}
  \item A vision encoder fine-tuning approach that aligns the representations of reference--target image pairs, enabling a generator trained on both self-paired and paired videos to be controlled by reference videos at inference.
  \item A streaming generative renderer that combines few-step chunkwise generation, a bounded historical context, and pipelined serving to synthesize video continuously from evolving reference videos.
  \item A complete real-time interactive system built on EdenLive, in which an upstream engine executes the game rules and maintains the world state while EdenLive renders the resulting proxy videos into the displayed stream; the system supports real-time previews of agent-built games with exact game state and appearance control through the target first frame, and extends to the offline re-rendering and stylization of recorded videos.
\end{itemize}

We evaluate both the learned representation and the complete renderer through image and video encoder ablations, short- and long-horizon generation comparisons, and runtime measurements. Compared with the pretrained DINOv3 encoder, the fine-tuned encoder improves the transfer from proxy conditions to detailed outputs in image generation and reduces camera rotation error in video generation, and the generation comparisons show competitive reference adherence and appearance preservation. The optimized 5B renderer exceeds 24 FPS at $1280\times704$ on a single NVIDIA H100, measured from model-side condition processing to decoded frames in CPU memory.


\section{Related Work}
\label{sec:related-work}

\subsection{Controllable Video Generation}
\label{sec:related-controllable-video}

Large pretrained video diffusion models~\citep{yang2025cogvideox,kong2024hunyuanvideo,wan2025wan,minimax2026h3} provide strong priors over appearance and motion, but precise structural control often requires additional conditioning. Beyond first-frame appearance editing~\citep{ouyang2024i2vedit,ku2024anyv2v}, a broad line of work introduces dense visual cues to guide scene structure, object motion, and camera motion, such as depth, edges, and segmentation~\citep{wang2023videocomposer,chen2024controlavideo,jiang2025vace,alhaija2025cosmos,ali2025world}, or through camera poses, trajectories, optical-flow-warped noise, and rendered 3D caches~\citep{he2025cameractrl,wang2024motionctrl,burgert2025gowiththeflow,ren2025gen3c}. These conditioning signals differ in both their representation and the level of structural detail they provide.

These conditioning interfaces also vary in how much scene structure they require, ranging from dense rendering buffers to coarse proxies and sparse geometric primitives. Buffer-based methods~\citep{richter2022enhancing,liang2025diffusionrenderer,huang2026generative,lin2026alayarender,chen2026video} receive dense rendering buffers to provide rich scene attributes for photorealistic image and video synthesis. Some works~\citep{cai2023generativerendering,kim2025videofrom3d} utilize coarse meshes and rendered proxies to reduce the required geometric detail while retaining control over layout and motion. ProxyUp~\citep{zhou2026proxyup} uses proxy videos with foreground masks to preserve selected dynamics while regenerating appearance and surroundings. Geometric conditions such as depth, 3D point tracks, and oriented bounding boxes also guide video generation~\citep{xu2026proxy2world,gu2025diffusionshader,bhat2026loosecontrolvideo}. These approaches rely on geometric representations or region-specific guidance that must be constructed or extracted from the source.

Inspired by the feature-based conditioning of Coarse-to-Real~\citep{gomeznogales2026coarsetoreal}, EdenLive learns a shared representation for references with varying appearance and geometric granularity. Whereas Coarse-to-Real uses a frozen DINOv3 encoder~\citep{simeoni2025dinov3}, we fine-tune the encoder on a large, independently curated set of reference--target image pairs to preserve shared structure while suppressing appearance differences. This alignment reduces reference appearance leakage and enables a generator trained on self-paired ordinary videos to generalize to proxy inputs.

\subsection{Interactive World Models}
\label{sec:related-world-models}

Interactive world models formulate environment simulation from generation history and user interaction. Genie~\citep{bruce2024genie} learns latent actions from unlabeled videos, while action-conditioned diffusion models demonstrate playable game simulation~\citep{alonso2024diamond,valevski2024gamengen}. Subsequent video world models extend action- and camera-conditioned generation across diverse environments~\citep{che2025gamegenx,li2025gamecraft,zhang2025matrix,he2025matrix,wang2026matrixgame3,huang2026solarwm,robbyant2026lingbotworld,sun2025worldplay}, with advances in real-time interaction and long-horizon generation~\citep{zhao2026minwm,zhu2026sanawm,jiang2026abot}. Interaction also extends to text-driven events and scene editing~\citep{parkerholder2025genie3,gao2026lingbotworld2,dreamxteam2026dreamxworld} and object interactions~\citep{xiong2026actworld}, while Cosmos 3~\citep{agarwal2026cosmos} unifies multimodal understanding, visual generation, and action prediction. When world evolution is modeled through observation prediction, consistency with underlying rules is learned rather than enforced by an executable state-transition mechanism, and control depends on the inputs the model has learned to interpret.

A recent trend in interactive world modeling is to decouple state evolution from visual rendering, using video models as renderers. The Project Eden research preview~\citep{vast2026projecteden} outlines a shared-state architecture in which camera-conditioned semantic and geometric constraints connect the evolving world state to generative rendering. Related efforts make world state explicit: StatePlay~\citep{lin2026stateplay} jointly predicts game-state variables and visual content, while Marionette~\citep{meng2026marionette} and MASS~\citep{cai2026mass} advance an explicit world state through learned dynamics and render it into observations. Other systems delegate state evolution to executable logic. Code World Model~\citep{chen2026codeworldmodel}, Programmable World Model~\citep{huang2026programmableworldmodel}, Oneira~\citep{yang2026oneira}, and CoDeR~\citep{fang2026coder} use coding agents to maintain and evolve explicit world states, which are translated into proxy videos or spatial conditions. AgentGarten~\citep{chi2026agentgarten} and Magpie~\citep{zhan2026magpie} advance states through simulators and game engines, while GameDirector~\citep{lin2026gamedirector} introduces an agentic layer that tracks game state and enforces gameplay rules. Several renderers use specialized geometric interfaces, including oriented boxes, depth and surface normals, or articulated poses~\citep{huang2026programmableworldmodel,chi2026agentgarten,meng2026marionette}. EdenLive learns a common reference-video interface across varying appearance and geometric granularity, allowing diverse upstream programs to condition the same renderer on inputs ranging from agent-built proxies to recorded videos.

\subsection{Acceleration, Distillation, and Streaming}
\label{sec:related-streaming}

Few-step diffusion methods reduce generation cost by distilling iterative sampling into fewer model evaluations. Latent Consistency Models~\citep{luo2023lcm} learn consistency mappings for few-step latent-space synthesis, while Distribution Matching Distillation~\citep{yin2024dmd,yin2024dmd2} trains a one-step generator to match a diffusion teacher's output distribution. Streaming video generation additionally requires causal prediction from generated histories. CausVid~\citep{yin2024bidirectional} distills a bidirectional teacher into a few-step causal generator, while Self Forcing~\citep{huang2026self} addresses the training-inference history mismatch through autoregressive training on the model's own predictions. Subsequent work extends generation to longer sequences~\citep{yang2025longlive,cui2025selfforcingpp} and improves autoregressive distillation through student initialization, rollout perturbation, and gradient propagation through historical context~\citep{zhu2026causalforcing,zhao2026causalforcingpp,zheng2026causalrcm,zhao2026maskforcing,zhuang2026selfgradientforcing}. Sustained streaming also requires bounded context and efficient execution. Attention sinks~\citep{xiao2024efficient}, combined with rolling windows, retain initial tokens and recent history while bounding the context size. Streaming pipelines use batched denoising and scheduling for continuous frame delivery~\citep{kodaira2025streamdiffusion,feng2026streamdiffusionv2}, while streaming video-to-video methods preserve temporal consistency through historical feature reuse or dedicated training objectives~\citep{liang2025streamv2v,zhao2026sanastreaming}. EdenLive combines few-step chunkwise autoregressive generation with a bounded cache containing an attention sink and a rolling window. Its serving system overlaps upstream simulation and reference encoding with generation, conditioning each chunk only on reference frames that have already arrived.

\section{Problem Formulation and System Overview}
\label{sec:system-overview}

\subsection{Problem Formulation}
\label{sec:problem-formulation}

We decouple the interaction-induced evolution of the world state from its
visual presentation: an upstream program maintains the world state explicitly,
whereas EdenLive acts as a reference-conditioned generative renderer that
synthesizes only its appearance. Given an $N$-frame reference video $r_{1:N}$,
a target first frame $y$, and a text condition $p$, EdenLive generates a
refined or restyled video
\begin{equation}
  \hat{x}_{1:N}=\mathcal{R}(r_{1:N},y,p),
  \label{eq:rendering-task}
\end{equation}
in which the three inputs play complementary roles: the reference video conveys
the evolving world state, namely the layout, camera motion, object
trajectories, and event timing; the first frame, aligned with the opening
reference view, anchors subject identity and appearance; and $p$ is either a
single prompt held fixed over the sequence or a time-varying prompt schedule,
which may include time-specific event descriptions in interactive applications.

Achieving this in real time poses two challenges: a generator conditioned on
reference videos that range from coarse proxies to recorded videos tends to
degrade toward their appearance, and training a model for real-time,
minute-scale generation is difficult. We address them with a vision
encoder that maps reference videos into a shared feature space
(\cref{sec:vision-encoder}) and a distilled, chunkwise autoregressive generator
(\cref{sec:video-model,sec:inference}), respectively.

\subsection{Real-Time Interactive System}
\label{sec:operating-modes}
\label{sec:module-boundaries}

\begin{figure}[t]
  \centering
  \includegraphics[width=\linewidth]{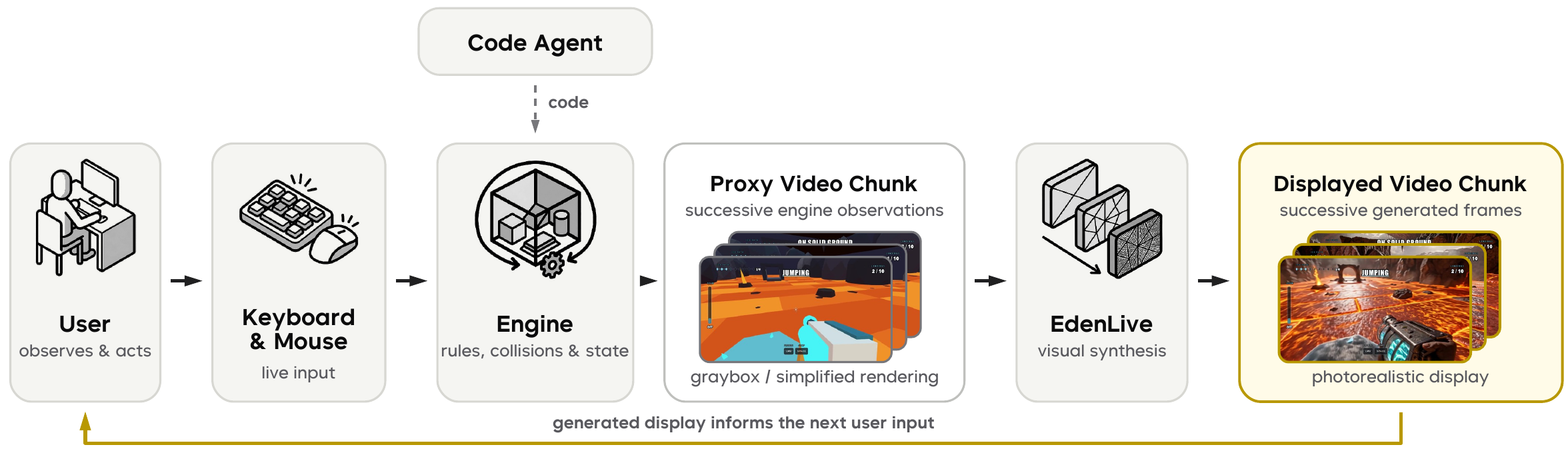}
  \caption{\textbf{Real-time interactive system built on EdenLive.} User input
  drives an upstream engine that maintains the rules and state and emits proxy
  video chunks, from which EdenLive synthesizes the displayed video; the
  displayed video in turn informs the user's next input.}
  \label{fig:system-overview}
\end{figure}

The real-time generation capability of EdenLive allows it to be integrated
into an interactive system that responds to user input as it arrives.
\cref{fig:system-overview} illustrates the system we build upon EdenLive, which
operates as a closed loop over successive chunks indexed by $k$. While viewing
the most recently displayed chunk $\hat{x}^{(k-1)}$, the user issues keyboard
and mouse actions $a_t$ at interaction steps $t\in\mathcal{I}_k$, where
$\mathcal{I}_k$ denotes the steps covered by chunk $k$. For concreteness, we
take as a running example an upstream game engine whose code is authored by a
coding agent (\cref{sec:game-agent}); the engine executes the rules,
collisions, and state updates through a transition function $\mathcal{T}$, and
an observation function $\mathcal{O}$ renders each updated state as a graybox
proxy frame:
\begin{equation}
  s_t=\mathcal{T}(s_{t-1},a_t), \qquad r_t=\mathcal{O}(s_t),
  \qquad t\in\mathcal{I}_k.
  \label{eq:interactive-loop}
\end{equation}
The proxy frames form the reference chunk
$r^{(k)}=\{r_t\}_{t\in\mathcal{I}_k}$, and the engine may additionally emit a
caption $e^{(k)}$ describing salient events within the chunk, which we append
to the static prompt $p$ to obtain the chunk-level text condition
$p^{(k)}=p\oplus e^{(k)}$. EdenLive then synthesizes the next displayed chunk
\begin{equation}
  \hat{x}^{(k)}
  =\mathcal{R}_{\mathrm{stream}}\bigl(r^{(k)},y,p^{(k)},\mathcal{H}_k\bigr),
  \label{eq:interactive-render}
\end{equation}
where $\mathcal{H}_k$ denotes the retained generation history, and
$\hat{x}^{(k)}$ in turn informs the user's next actions, closing the loop.
With the state $s_t$ conveyed to EdenLive only through $r^{(k)}$ and
$p^{(k)}$, the renderer can be paired with diverse upstream programs without
application-specific interfaces. Under this division of responsibility,
collisions, scores, health bars, and other discrete outcomes are computed by
$\mathcal{T}$ rather than inferred from generated pixels, and exact text and
numerical indicators can be rendered directly from $s_t$ and composited over
the generated video. In contrast to
recent interactive video world
models~\citep{robbyant2026lingbotworld,gao2026lingbotworld2,sun2025worldplay,zhang2026worldplay2,zhang2026echowm},
which model dynamics and appearance jointly and therefore cannot guarantee that
such outcomes remain consistent with the underlying rules, our design keeps
rule execution in the engine and dedicates the model to visual synthesis.

\subsection{Offline Re-rendering System}
\label{sec:offline-rerendering}

For offline applications, EdenLive re-renders or restyles existing footage,
taking as the reference video $r_{1:N}$ a complete recorded video or animation
whose frames are all available before generation.
For a fixed-length clip, it generates
\begin{equation}
  \hat{x}_{1:N}=\mathcal{R}_{\mathrm{bi}}\bigl(r_{1:N},y,p\bigr),
  \label{eq:offline-render}
\end{equation}
where $\mathcal{R}_{\mathrm{bi}}$ denotes bidirectional generation that jointly
synthesizes all $N$ output frames conditioned on the entire clip $r_{1:N}$,
$y$ is the target first frame that anchors the output appearance, $p$ is a
text condition authored in advance as either a single prompt or a time-varying
prompt schedule, and $\hat{x}_{1:N}$ is the re-rendered video. Longer videos
are instead processed in successive chunks by the streaming renderer
$\mathcal{R}_{\mathrm{stream}}$ of \cref{eq:interactive-render}, with each
reference chunk $r^{(k)}$ taken directly from the recorded sequence. This mode
makes EdenLive applicable to visual content creation, such as film, animation,
and game production, as well as to data synthesis for embodied intelligence.

\section{Method}
\label{sec:method}

\subsection{Data}
\label{sec:data}

Training EdenLive requires reference--target video pairs with reliable
correspondence. We construct such pairs through fine-to-coarse transformations
of real-world and game-rendered videos and through coarse-to-fine synthesis
from agent-built 3D proxy videos~\citep{anthropic2026claudecode}, and we
complement them with unpaired open-source videos to improve generalization.
Neither source guarantees perfect supervision, and we therefore curate each
separately: paired data curation (\cref{sec:data-correspondence}) screens for
spatial and temporal alignment, geometric granularity, and temporal
consistency, whereas unpaired data curation (\cref{sec:data-unpaired}) screens
for visual quality, motion intensity, and semantic suitability.

\begin{figure}[H]
  \centering
  \includegraphics[width=\linewidth]{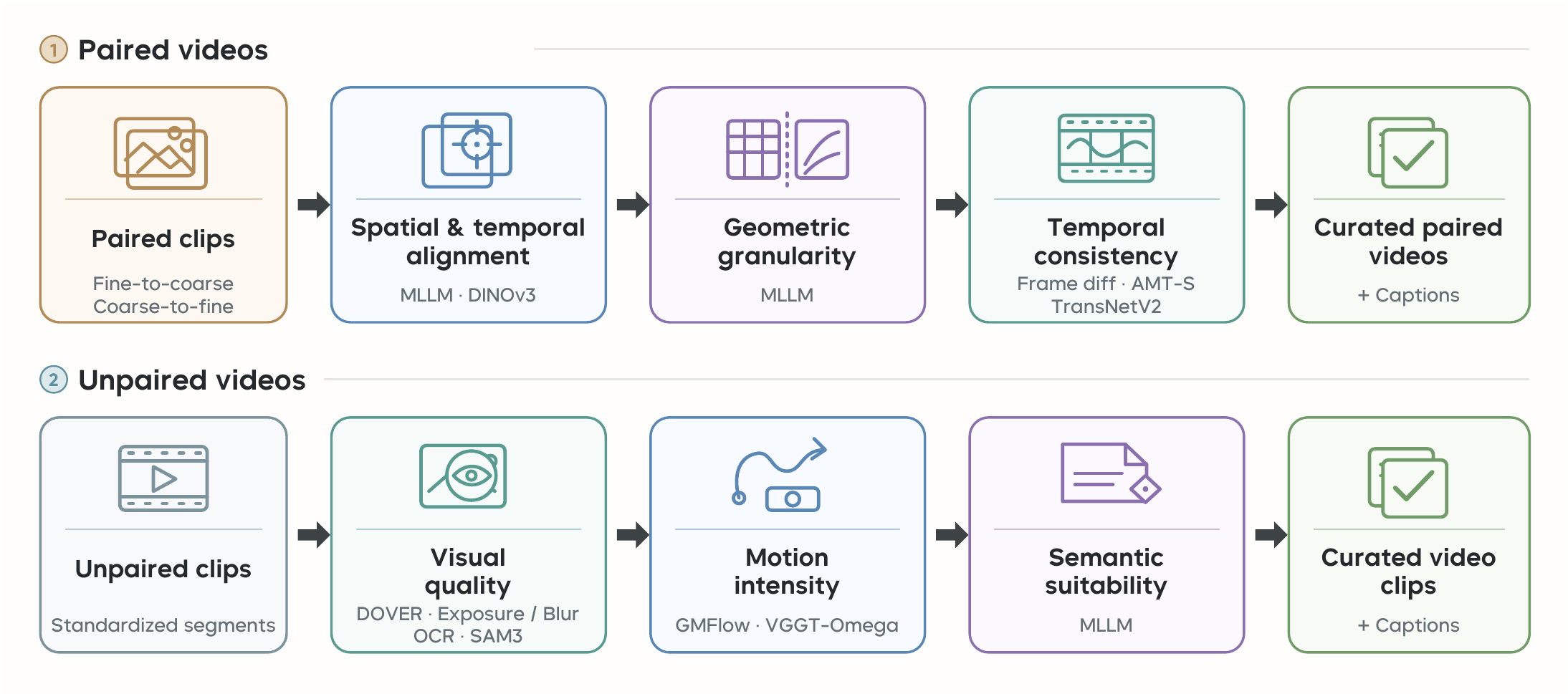}
  \caption{Data curation pipeline. Paired reference--target videos and
  unpaired open-source videos are screened by separate pipelines, and the
  curated data from both sources are accompanied by captions.}
  \label{fig:data-pipeline}
\end{figure}

\subsubsection{Paired Data Curation}
\label{sec:data-correspondence}

\paragraph{Spatial and temporal alignment.}
Reference and target frames at the same index must depict corresponding scene
states. We stack frames sampled at identical indices from both videos and use
a multimodal large language model (MLLM)~\citep{bai2025qwen3} to
assess their scene layout, viewpoint, and object placement, as well as camera
motion and object trajectories across the sequence. We additionally average
the cosine similarity between DINOv3~\citep{simeoni2025dinov3} patch features
at corresponding grid positions to obtain a per-frame alignment score.

\paragraph{Geometric granularity.}
During pair construction, the generated video may degrade toward its input:
a fine-to-coarse reference may retain the detailed geometry of its source
video, and a coarse-to-fine target may inherit the simplified geometry of its
proxy. We prompt the MLLM to score whether sampled frames of the generated
video exhibit the intended level of geometric detail, and discard pairs whose
scores fall below a threshold.

\paragraph{Temporal consistency.}
We measure the intensity variation of each reference video as the mean absolute
difference between consecutive sampled frames, its motion smoothness as the
interpolation error of AMT-S~\citep{li2023amt}, and its shot transitions with
TransNetV2~\citep{soucek2024transnet}, and exclude references with excessive
flicker, irregular motion, or abrupt discontinuities.

\subsubsection{Unpaired Data Curation}
\label{sec:data-unpaired}

\paragraph{Visual quality.}
We split each video into segments that do not cross editing boundaries using
shot or transition detection, score each segment with
DOVER~\citep{wu2023dover}, mean brightness, and Laplacian-based sharpness, and
detect visible text with PaddleOCR~\citep{paddlepaddle2026paddleocr} and
watermarks, logos, and borders with SAM3~\citep{carion2026sam}. Based on these
measurements, we remove clips that are degraded, poorly exposed, blurred, or
visually obstructed.

\paragraph{Motion intensity.}
We measure image motion as the average magnitude of
GMFlow~\citep{xu2022gmflow} optical flow between sampled neighboring frames,
and camera motion as the mean angular speed during rotation and the peak
angular speed derived from VGGT-Omega~\citep{wang2026vggt} camera poses,
and exclude clips with sustained fast rotation or abrupt viewpoint changes.

\paragraph{Semantic suitability.}
From sampled frames of each clip, the MLLM generates a descriptive caption and
multi-label category annotations under a fixed taxonomy; we exclude clips with
any label in a predefined exclusion set and retain the captions with the
selected clips.

\subsection{Vision Encoder}
\label{sec:vision-encoder}

\subsubsection{Shared Feature Space}
\label{sec:encoder-representation}

EdenLive accepts reference videos ranging from graybox proxies to recorded
footage. These references convey the desired layout and motion, but their
appearance may differ from the intended output. We therefore fine-tune a
vision encoder on a large, independently curated set of reference--target
image pairs so that references and targets that share the same layout are
mapped to a shared feature space that retains their common structure while
suppressing their appearance differences, which reduces reference
appearance leakage in the generated output. This shared space
allows a generator trained on self-paired ordinary videos (conditioned on
their own features) to generalize to proxy inputs at inference.

Inspired by Coarse-to-Real~\citep{gomeznogales2026coarsetoreal}, we initialize the
vision encoder $E_{\phi}$ from pretrained DINOv3
ViT-L/16~\citep{simeoni2025dinov3}. Reference and target images share the
same backbone and learned linear projection. For an input image $I$, we
project each backbone patch token and apply L2 normalization, yielding
unit-normalized features $\mathbf{f}_q(I)$ at spatial position $q$ and the
feature grid $E_{\phi}(I)=[\mathbf{f}_q(I)]_q$ of spatial resolution
$\bar{H}\times\bar{W}$. The parameter set $\phi$ collects the backbone and
projection parameters. Both are updated during fine-tuning and frozen during
downstream generator training. For video conditioning, we apply this image encoder frame by
frame and leave temporal modeling to the downstream video generator. We
next describe how we fine-tune the encoder on reference--target image
pairs to align corresponding content in this shared feature space.

\subsubsection{Representation Learning}
\label{sec:encoder-training}

To exploit both the dense correspondence within each reference--target pair
and the contrast across samples, we fine-tune the encoder with a combination of
supervised and contrastive learning, complemented by domain-adversarial
learning. Let $\{(I_i^{\mathrm{ref}},I_i^{\mathrm{tgt}})\}_{i=1}^{B}$ denote
a batch of $B$ reference--target image pairs, where $B$ is the global batch
size across training workers, and let
$\mathbf{f}_{i,q}^{\mathrm{ref}}$ and $\mathbf{f}_{i,q}^{\mathrm{tgt}}$
denote the normalized features of $I_i^{\mathrm{ref}}$ and
$I_i^{\mathrm{tgt}}$ at patch $q$.

\paragraph{Supervised learning.}
Given that the reference and target images in each pair share the same
layout, we directly supervise the encoder by aligning their features at
corresponding grid positions:
\begin{equation}
  \mathcal{L}_{\mathrm{align}}
  = \frac{1}{B\bar{H}\bar{W}}\sum_{i=1}^{B}\sum_{q}
    \left(1-\left\langle\mathbf{f}_{i,q}^{\mathrm{ref}},\mathbf{f}_{i,q}^{\mathrm{tgt}}\right\rangle\right),
  \label{eq:encoder-alignment}
\end{equation}
where $\langle\cdot,\cdot\rangle$ denotes the inner product, which equals
the cosine similarity for the unit-normalized features.

\paragraph{Patch-level contrastive learning.}
To preserve discrimination across samples, we apply a symmetric,
multi-positive InfoNCE objective~\citep{oord2018cpc} between domains
at matching spatial positions. The positive set $\mathcal{P}(i)$
includes pair $i$ and pairs sharing its group identifier, such as
multiple references of the same target image; all other pairs in the
batch are negatives. For query domain $U$ and candidate domain $V$:
\begin{equation}
  \ell_{i,q}^{U\rightarrow V}
  = -\log
    \frac{\displaystyle\sum_{j\in\mathcal{P}(i)}
      \exp\!\left(\left\langle\mathbf{f}_{i,q}^{U},\mathbf{f}_{j,q}^{V}\right\rangle/\tau\right)}
    {\displaystyle\sum_{j=1}^{B}
      \exp\!\left(\left\langle\mathbf{f}_{i,q}^{U},\mathbf{f}_{j,q}^{V}\right\rangle/\tau\right)},
  \label{eq:encoder-contrastive}
\end{equation}
where $\tau=0.07$ is the temperature. We obtain $\mathcal{L}_{\mathrm{ctr}}$
by averaging $\ell_{i,q}^{U\rightarrow V}$ over all samples, spatial
positions, and both reference-to-target and target-to-reference directions.

\paragraph{Domain-adversarial learning.}
To suppress domain-specific cues, we train a transformer discriminator
$D_{\psi}$ on the complete projected feature grid
$\mathbf{F}_i^{U}=[\mathbf{f}_{i,q}^{U}]_{q}$, $U\in\{\mathrm{ref},\mathrm{tgt}\}$,
with target and reference grids labeled 1 and 0, respectively:
\begin{equation}
  \mathcal{L}_{\mathrm{dom}}
  = -\frac{1}{2B}\sum_{i=1}^{B}
    \left[\log\left(1-D_{\psi}(\mathbf{F}_i^{\mathrm{ref}})\right)
          +\log D_{\psi}(\mathbf{F}_i^{\mathrm{tgt}})\right].
  \label{eq:encoder-domain}
\end{equation}
The discriminator minimizes $\mathcal{L}_{\mathrm{dom}}$, while gradient
reversal~\citep{ganin2016domainadversarial} sends a reversed and scaled
gradient to the encoder, updating both in a single backward pass.

\paragraph{Overall objective.}
Combining the three terms, we minimize
\begin{equation}
  \mathcal{L}_{\mathrm{enc}}
    = \mathcal{L}_{\mathrm{align}}+\lambda_{\mathrm{ctr}}\mathcal{L}_{\mathrm{ctr}}
      -\lambda_{\mathrm{dom}}\mathcal{L}_{\mathrm{dom}},
  \qquad
  \mathcal{L}_{\mathrm{disc}}=\mathcal{L}_{\mathrm{dom}},
  \label{eq:encoder-objectives}
\end{equation}
with respect to $\phi$ and $\psi$, respectively, where
$\lambda_{\mathrm{ctr}}=0.5$ weights the contrastive term and the reversal
coefficient $\lambda_{\mathrm{dom}}=0.1\min(n/2000,1)$ increases linearly over the first
2000 optimization steps $n$ and remains constant thereafter.


\subsection{Reference-Conditioned Streaming Video Generation}
\label{sec:video-model}
\label{sec:training}

We initialize the video generator from two pretrained latent video diffusion
transformers, Wan2.2-TI2V-5B and Wan2.1-I2V-14B~\citep{wan2025wan}, and
progressively adapt them for reference conditioning, chunk-causal
autoregressive generation, and few-step sampling. To realize the rendering
interface in \cref{eq:rendering-task}, dense features extracted from the
reference video by the frozen vision encoder $E_{\phi}$
(\cref{sec:vision-encoder}) serve as the condition through which the world
state is conveyed to the generator, alongside the target first frame and the
text prompt.

\subsubsection{Reference-Conditioned Video Generation}
\label{sec:feature-conditioned-video}

\paragraph{Reference injection.}
The pretrained generators operate in the latent space of a video VAE, which
compresses the input video by a temporal factor $\rho_t$. To align the
reference with these latent time steps, we encode one reference frame out of
every $\rho_t$ frames. Each encoded frame is a feature grid of $C_r$ channels
at resolution $\bar{H}\times\bar{W}$ (\cref{sec:vision-encoder}); we resize it
to the spatial size of a latent frame and concatenate the resulting features
with the native DiT input along the channel dimension, widening the
patch-embedding projection by $C_r$ zero-initialized input channels. With our encoder mapping references of different appearance
into a shared feature space (\cref{sec:vision-encoder}), this concatenation
injects the reference while mitigating the degradation of the output toward
the reference appearance. Compared with token concatenation or additional
cross-attention layers, it also leaves the token length and the attention cost
of the base model unchanged.

\paragraph{Self-paired training.}
\label{sec:video-flow-matching}
The shared feature space further allows us to construct self-paired examples
from unpaired videos, in which the reference and the target are the same clip
and only the reference branch receives appearance perturbations before
encoding, so that the generator is discouraged from reproducing the target by
copying the reference appearance. Self-paired examples thus turn abundant
unpaired videos into self-supervised training data, and we combine them with
paired reference--target examples, which share the underlying motion but
differ in rendering and anchor the intended cross-domain behavior.
We train the generator with flow matching~\citep{lipman2023flowmatching},
minimizing the squared error between its predicted velocity and the
flow-matching target, on all latent frames except the conditioned first frame.

\subsubsection{Autoregressive Video Generation}
\label{sec:training-stages}

To satisfy the chunk-causal streaming requirement in
\cref{sec:module-boundaries}, we convert the bidirectional model of
\cref{sec:feature-conditioned-video} into a causal, few-step autoregressive
generator, a transition that has been explored in prior
work~\citep{yin2024bidirectional,huang2026self,cui2025selfforcingpp,zhu2026causalforcing,zhao2026causalforcingpp,zhuang2026selfgradientforcing}.
Specifically, teacher-forcing supervised fine-tuning (SFT) first adapts the
model to chunk-causal attention, and few-step distillation on the model's own
rollouts then concludes training.

\paragraph{Teacher-forcing SFT.}
To expose the model to the causal structure used at inference while retaining
the efficiency of parallel training, we divide a
latent sequence into chunks $\mathcal{C}_k$ of $L$ latent frames and, within a
single forward pass, process the two-copy sequence
$[\,z^{\mathrm{clean}}_{1:T}\;|\;z^{\mathrm{noisy}}_{1:T}\,]$, in which the
clean copy serves as the history and the noisy copy as the prediction target.
The attention mask allows a noisy query in $\mathcal{C}_k$ to attend to the
clean history preceding $\mathcal{C}_k$ and to the noisy tokens within
$\mathcal{C}_k$, but never to future chunks, whereas clean queries attend only
to clean history. To match deployment, we further bound the context to $M$
latent frames, so that the mask reproduces the key/value visibility of the
streaming cache within a single teacher-forcing forward pass.

\paragraph{Few-step distillation.}
\label{sec:few-step-distillation}
The model is trained on ground-truth history during teacher-forcing SFT, whereas
at inference it conditions on its own previously generated chunks. We close
this gap with few-step distillation on the model's own rollouts, initialized
from teacher-forcing SFT and following the on-policy design of Self
Forcing~\citep{huang2026self} and the rollout--replay formulation of
Self-Gradient Forcing~\citep{zhuang2026selfgradientforcing}. We generate chunks
autoregressively with a few-step denoising schedule and a bounded key/value
cache of $M$ latent frames, whose first $S$ latent frames form a permanent
prefix and whose remainder holds the most recent history, and commit each
predicted clean chunk to the cache before proceeding to the next one. The
rollout states are then detached and replayed in a differentiable
teacher-forcing pass whose attention visibility and rotary positions match
those of the inference cache (\cref{sec:inference-pipeline}), which allows
gradients to reach the generator without backpropagating through the entire
denoising rollout.

For the generator update, a frozen real score model, namely the bidirectional
model of \cref{sec:feature-conditioned-video}, and a learned fake score model
evaluate noisy versions of the replayed samples, following the
score-difference construction of distribution matching
distillation~\citep{yin2024dmd}. The normalized difference between their
predictions of the clean latent, $g\propto\hat{z}_0^{\mathrm{fake}}-\hat{z}_0^{\mathrm{real}}$,
supplies the update direction for the generated latent $z_{\mathrm{gen}}$, and the
generator minimizes the stop-gradient objective
\begin{equation}
  \mathcal{L}_{\mathrm{SGF}}
  = \frac{1}{2}\left\|z_{\mathrm{gen}}-
      \operatorname{stopgrad}(z_{\mathrm{gen}}-g)\right\|_2^2,
  \label{eq:sgf-objective}
\end{equation}
whose gradient with respect to $z_{\mathrm{gen}}$ equals $g$, while the fake
score model is trained on generated samples with the same flow-matching loss.
Both updates exclude the conditioned first frame.

\subsection{Real-Time Inference}
\label{sec:inference}

To support real-time interaction with programs such as the agent-built
games, we build a serving system that comprises four stages---player
interaction, program simulation, generative rendering, and video
streaming---and requires no additional training.
\cref{sec:inference-pipeline} describes the inference-time adaptations
of the generator and the serving optimizations we adopt, and
\cref{sec:inference-infrastructure} presents the module pipeline that
couples the four stages, as illustrated in \cref{fig:inference-pipeline}.

\subsubsection{Autoregressive Streaming Generation}
\label{sec:inference-pipeline}

At inference, EdenLive generates the latent stream in chunks of $L$
latent frames and, as in training, attends to a bounded cache of $M$
latent frames, of which the first $S$ form a permanent attention
sink~\citep{xiao2024efficient} and the rest a rolling window. Each chunk
is sampled in four denoising steps without classifier-free guidance, so
that only the conditional branch and a single key/value cache are
required. We make three inference-time adaptations to this procedure.

\paragraph{RoPE repositioning.}
Under a 3D rotary embedding~\citep{su2024roformer}, attention logits
depend on the temporal offset between query and key; since sink keys
keep their original indices while queries advance with the stream, this
offset soon exceeds the range seen in training. We instead index frames
by cache slot: keys are cached without rotation, and queries and keys
are rotated at attention time according to their current slots. Once
the cache is full, the temporal indices of the cached frames, from
oldest to newest, are fixed to
\begin{equation}
  \bigl[\,
  \underbrace{0,\ldots,S{-}1}_{\text{sink}},\;
  \underbrace{S,\ldots,M{-}L{-}1}_{\text{window history}},\;
  \underbrace{M{-}L,\ldots,M{-}1}_{\text{current chunk}}
  \,\bigr],
  \label{eq:rope-repositioning}
\end{equation}
so that query--key offsets remain within the training range throughout
the session.

\paragraph{Lightweight decoding.}
To reduce per-chunk decoding latency, we replace the native VAE decoder
with the lightweight LightTAE decoder of LightX2V~\citep{lightx2v2025},
which shares the compression ratios of the corresponding backbone and
can therefore decode the same latents.

\paragraph{Event-driven text conditioning.}
In our game instantiation, the program emits a short sentence for each
salient gameplay event, such as a landed hit, and the text condition of
a chunk appends the recent event sentences to the static scene prompt.
The updated embeddings replace only the cross-attention key/value cache,
leaving the self-attention history intact.

\paragraph{Serving optimizations.}
Following OmniDreams~\citep{nvidia2026omnidreams}, we build the
inference system upon FlashDreams~\citep{flashdreams2026}, and compile
the transformer and the decoder with
\texttt{torch.compile}~\citep{ansel2024pytorch}. At the start of a
session, the generator warms up until the key/value cache reaches its
full $M$ frames; since the key/value tensors are pre-allocated at full
size, the attended length and hence all tensor shapes remain fixed from
then on, and we capture the transformer
step once as a CUDA graph and replay it for every subsequent chunk. In
the multi-GPU setting, we additionally shard the token sequence of the
diffusion transformer with Ulysses-style sequence
parallelism~\citep{jacobs2023deepspeed}.

\subsubsection{Module Pipeline}
\label{sec:inference-infrastructure}

\begin{figure}[t]
  \centering
  \includegraphics[width=\linewidth]{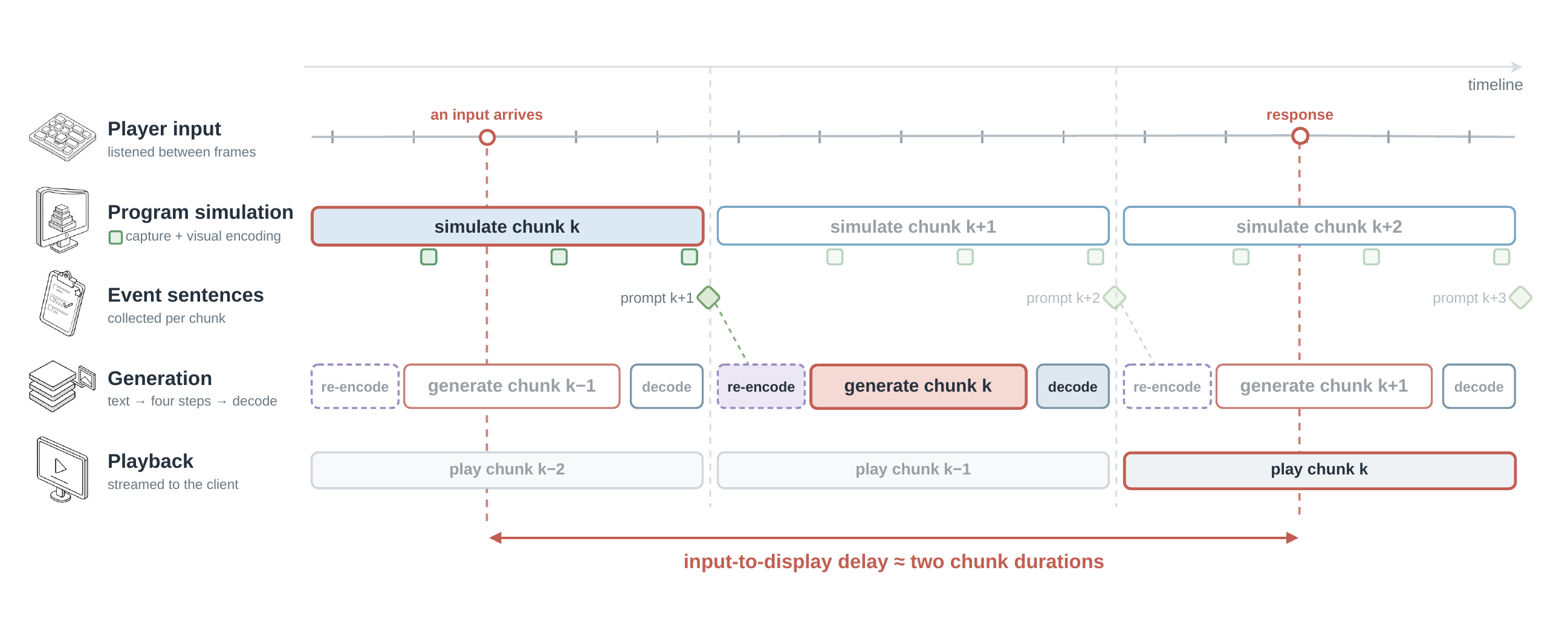}
  \caption{\textbf{Module pipeline over three consecutive chunks.}
  Time flows left to right, and each column spans one chunk duration in
  steady state. Simulation and proxy rasterization of chunk $k$ overlap
  the generation of chunk $k{-}1$ (one-chunk lookahead), and each
  captured proxy frame (green squares) is visually encoded as it is
  rendered. The generation row is serial: text re-encoding (only when
  the composed prompt has changed), four denoising steps, and decoding.
  The red marker denotes a player input that arrives during the
  generation of chunk $k{-}1$.}
  \label{fig:inference-pipeline}
\end{figure}

Real-time interaction requires the program, the encoders, and the
generator to sustain a common frame rate, and a player action to appear
in the displayed video as early as the causal generator permits. Rather
than executing the stages sequentially, which adds the time of every
stage to each chunk, we pipeline them with a one-chunk lookahead
(\cref{fig:inference-pipeline}) that hides simulation and encoding
behind generation and thus raises throughput.

\paragraph{Player interaction and program simulation.}
The program owns the game logic and the world state and advances at a
fixed simulation step that is independent of the generator. For visual
encoding, we capture one proxy frame per latent frame, namely the last
frame of each group of four, which matches the 4× temporal
compression of the video VAE.

\paragraph{Generative rendering and streaming.}
Before the generator starts chunk $k{-}1$, a dedicated worker begins
simulating and rendering chunk $k$ concurrently with the denoising of
chunk $k{-}1$, and
the visual encoding of chunk $k$ is chained to that rendering on a
separate GPU stream, so that its features are ready when chunk $k$ is
denoised; only the opening chunk exposes rendering and encoding on the
critical path. To keep simulation and generation on a common clock, we
stretch the rendering time of chunk $k$ to
$\tau^{\mathrm{render}}_{k} = \max\bigl(\tau^{\mathrm{gen}}_{k-1},\,
n_{k}/f_{\text{pre}}\bigr)$, where $\tau^{\mathrm{gen}}_{k-1}$ is the
wall time of the preceding generation, $n_{k}$ is the number of frames
in the chunk, and $f_{\text{pre}}$ is the upper bound on the
presentation rate, so that the program state never advances ahead of
the generated video. The text condition of chunk $k$, in contrast, is
complete only once its simulation has finished. Since text encoding and
LightTAE decoding are inexpensive relative to denoising, we keep both on
the critical path: the generator produces chunk $k$ from the $L$
encoded reference frames, the text cache, and the self-attention
history, and the decoded frames are streamed to the client over WebRTC,
which also carries keyboard and mouse events back.

\paragraph{Response delay and chunk size.}
Under this schedule, an input that arrives during the generation of
chunk $k{-}1$ enters the simulation of chunk $k$ and becomes visible
only once chunk $k$ has been generated, decoded, and played back; in
steady state, the input-to-display delay is therefore about two chunk
durations plus transmission and scales with the chunk length $L$. A
shorter chunk reduces this delay, but a rollout of fixed duration then
involves more autoregressive steps and is more prone to drift, and each
step denoises fewer tokens, which lowers GPU parallelism and the
achievable frame rate. We use $L=3$ latent frames to trade off the
response delay against these costs.

\section{Experiments}
\label{sec:experiments}

We evaluate EdenLive through short- and long-horizon video generation, runtime measurements, and encoder fine-tuning ablations.

\subsection{Evaluation Setup}
\label{sec:evaluation-setup}

\paragraph{Evaluation dataset.}
Our evaluation set spans diverse scenes, subject motions, camera movements, and interactions, including video restyling scenarios.
The short- and long-horizon evaluations target five- and thirty-second videos, respectively. Each sample provides a reference video, a target first frame, and text conditions. The reference conveys scene layout, camera motion, and coarse dynamics, while the target first frame specifies the desired subject appearance and visual style.

\paragraph{Baselines and generation settings.}
The short-horizon baselines are C2R~\citep{gomeznogales2026coarsetoreal}, CWM~\citep{chen2026codeworldmodel}, depth-conditioned Wan2.1-VACE-14B (VACE)~\citep{jiang2025vace,wan2025wan}, LTX-2.5 22B with the Layout-to-Render IC-LoRA (LTX~2.5)~\citep{hacohen2026ltx,huang2024context,lightricks2026ltx25layout}, Seedance~2.0~\citep{seedance2026seedance}, and MiniMax~H3~\citep{minimax2026h3}. We compare them with the bidirectional 5B and 14B configurations of EdenLive. The long-horizon comparison evaluates autoregressive methods, including AgentGarten~\citep{chi2026agentgarten}, StreamCWM~\citep{liao2026streamingcwm}, and the 5B and 14B configurations of EdenLive. Each method uses its supported conditioning interface.

For VACE, we provide depth estimated by DA3~\citep{lin2025depthanything3} from the reference video, the target first frame as a reference image, and the text prompt.
To adapt StreamCWM to our reference inputs, we use OneFormer~\citep{jain2023oneformer} semantic predictions and ViPE--DA3~\citep{huang2025vipe,lin2025depthanything3} depth estimates, while keeping the generator weights unchanged.

Short-horizon comparisons use a static prompt. For long-horizon generation, EdenLive combines a static prompt with dynamic prompts associated with temporal intervals, whereas AgentGarten and StreamCWM use a static prompt.

\paragraph{Evaluation metrics.}
We evaluate reference control, first-frame consistency, text alignment, temporal consistency, and visual quality using the metrics below.

\paragraph{Reference control.}
Reference-DINO Patch averages cosine similarities between corresponding spatial tokens, using the same frozen, fine-tuned DINOv3-L/16 encoder~\citep{simeoni2025dinov3} and projection for all methods. We also independently estimate reference and generated camera trajectories with DA3~\citep{lin2025depthanything3}, expressing each relative to its initial pose. Camera Rotation Error is the mean angular difference in degrees; Camera Translation Error is the mean positional distance after least-squares scale alignment, in the reference reconstruction scale. Both feature and trajectory comparisons align clips at normalized temporal positions.

\paragraph{First-frame consistency.}
I2V Subject and I2V Background measure preservation of the target first frame using VBench++~\citep{huang2025vbenchpp}.

\paragraph{Text alignment.}
VQAScore~\citep{lin2024evaluating} measures video--text semantic alignment using the Qwen2.5-VL-3B~\citep{bai2025qwen25vl} video backend.

\paragraph{Temporal consistency.}
For long videos, we use VBL Subject~\citep{huang2025vbenchpp} with semantic scene splitting disabled, and Helios Aesthetic Drift~\citep{yuan2026helios}, which compares aesthetic quality over the first and last 15\% of frames.

\paragraph{Visual quality.}
DOVER-Technical~\citep{wu2023dover} measures technical quality, applying the official standardization and sigmoid mapping to 0--100 per video before averaging. We use VBL Aesthetic for long videos~\citep{huang2025vbenchpp}.

\begin{figure}[!htbp]
  \centering
  \includegraphics[width=\linewidth]{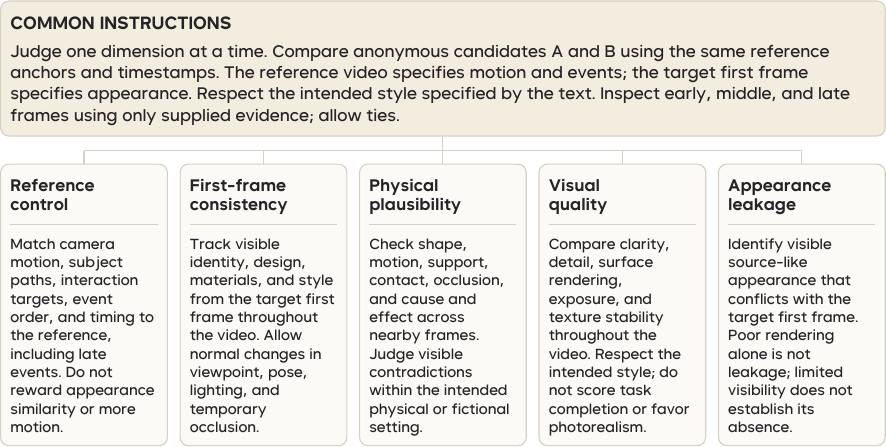}
  \caption{\textbf{Core evaluation instructions.} Condensed shared and dimension-specific instructions used by Gemini-3.8-Flash for pairwise assessment. Each comparison evaluates one dimension independently.}
  \label{fig:judge-prompts}
\end{figure}

\paragraph{VLM-based pairwise evaluation.}
We additionally use Gemini-3.8-Flash to assess a 45-case subset of the long-horizon evaluation set. The judge receives the target first frame, text conditions, and reference and candidate frame sequences sampled synchronously at 2 fps. It independently evaluates reference control, first-frame consistency, physical plausibility, visual quality, and reference-appearance leakage, following the core instructions in \cref{fig:judge-prompts}. We evaluate every model pair in both presentation orders, average the order-swapped preferences, and fit a Bradley--Terry model separately for each dimension to obtain Elo ratings. Higher ratings indicate stronger preference; for Leakage Avoidance, they indicate less reference-appearance leakage.

\begingroup
\setlength{\intextsep}{0pt}
\setlength{\parskip}{0pt}
\begin{figure}[p]
  \centering
  \captionsetup{skip=4pt}
  \includegraphics[width=\linewidth,trim=7bp 7bp 7bp 4bp,clip]{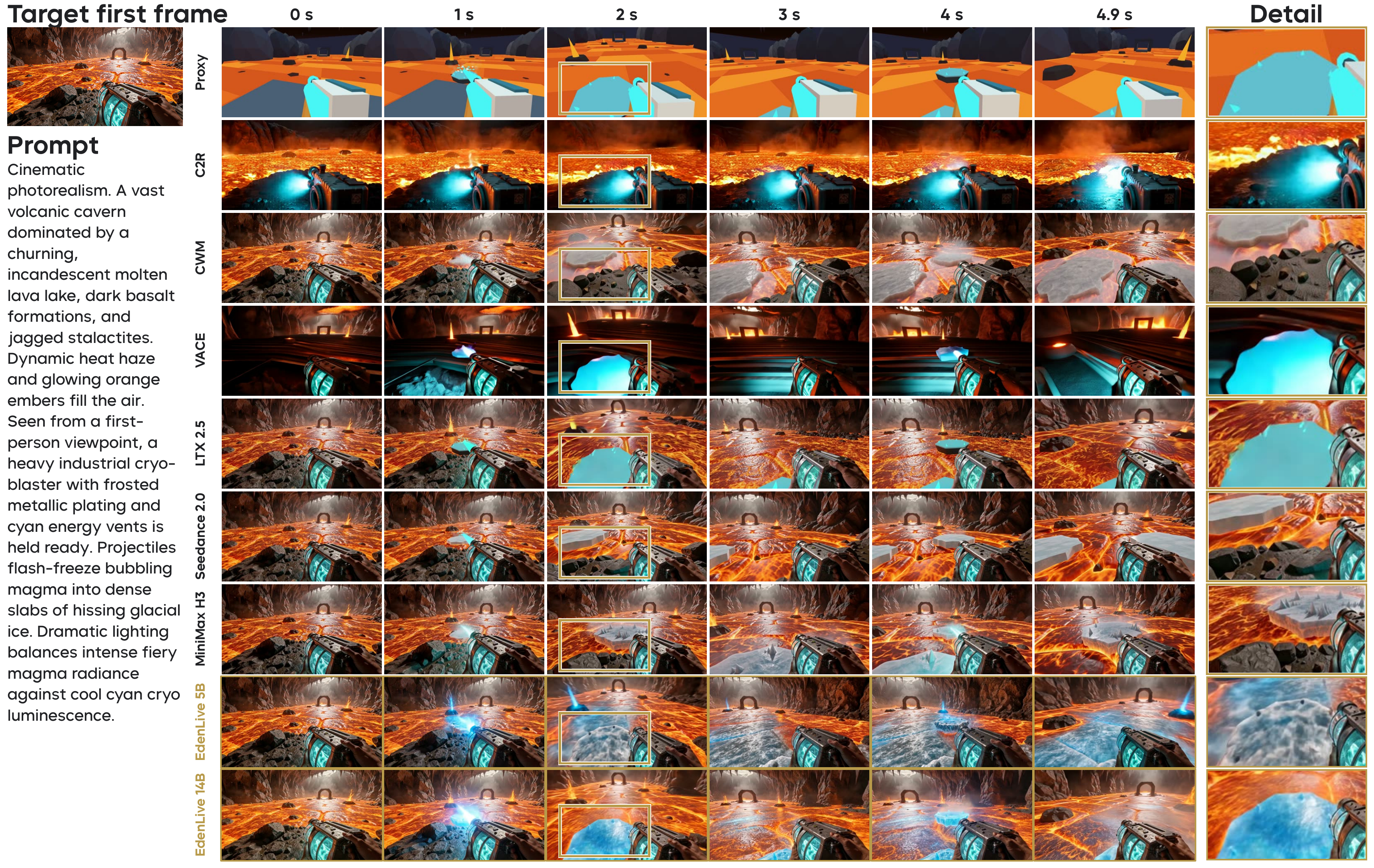}\par
  \vspace{3pt}\nointerlineskip
  \includegraphics[width=\linewidth,trim=7bp 7bp 7bp 4bp,clip]{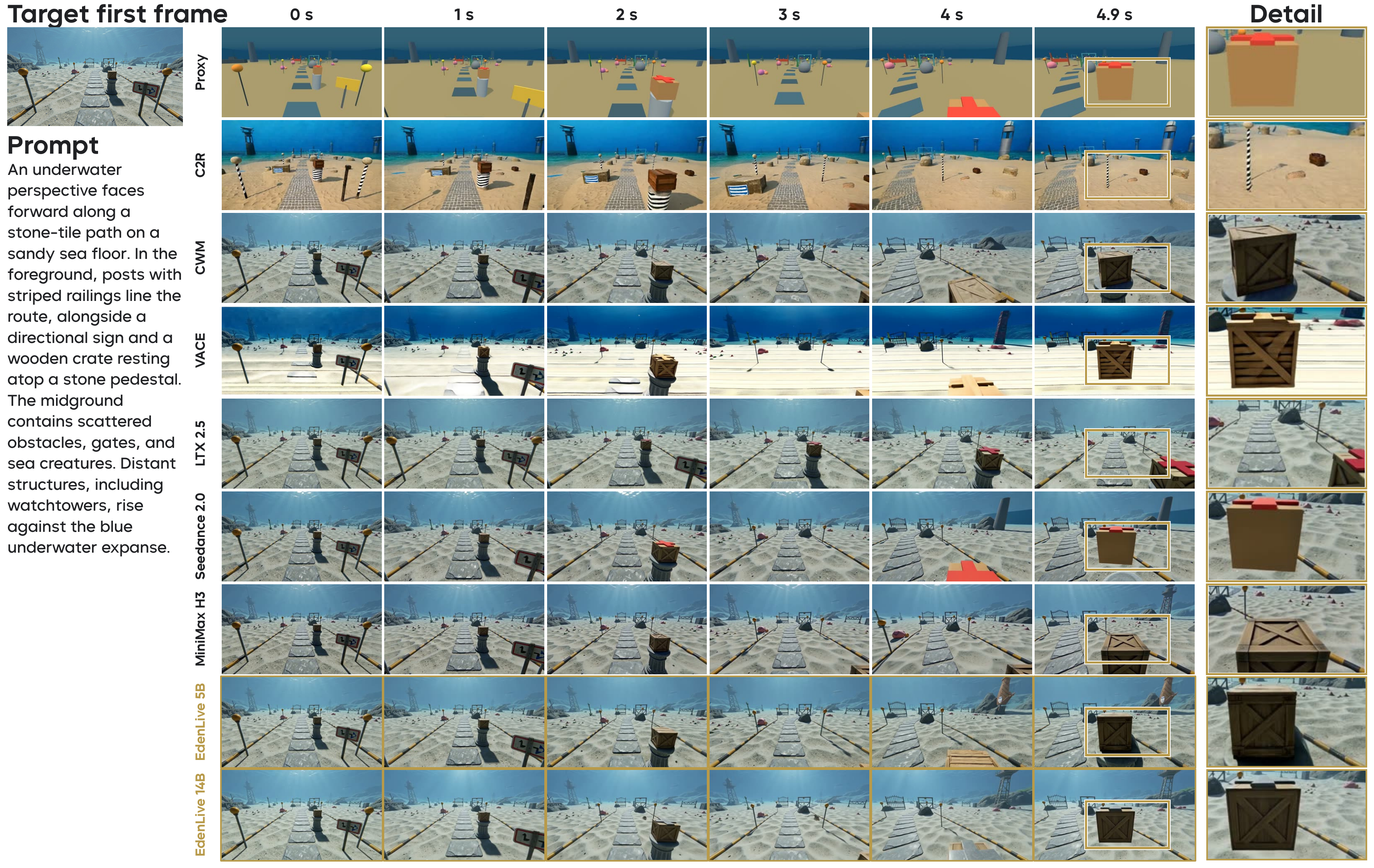}
  \caption{Short-horizon qualitative comparison: ice platform (top) and underwater path (bottom). Each panel shows the target first frame, prompt, and temporally aligned proxy and model outputs. EdenLive 5B and 14B occupy the bottom two rows.}
  \label{fig:eval-short}
\end{figure}
\endgroup

\FloatBarrier

\begin{samepage}
\subsection{Short-Horizon Video Generation}
\label{sec:quality-results}
\label{sec:short-horizon-results}

\cref{fig:eval-short} illustrates how EdenLive combines reference structure with target appearance. In the ice-platform scene, the model preserves the lava cavern and weapon appearance shown in the target first frame, while rendering the simplified ice platforms in the proxy with ice and snow textures. In the underwater-path scene, both configurations retain the main appearance of the stone-tile path, wooden crates, and underwater environment, while depicting spatial relationships corresponding to changes in the reference viewpoint.
\par
\end{samepage}

\subsection{Long-Horizon Video Generation}
\label{sec:long-horizon-results}

\paragraph{Quantitative results.}
\cref{tab:eval-long} compares long-horizon generation across five evaluation dimensions, complemented by VLM-based pairwise assessment.
EdenLive 14B achieves the lowest camera rotation error and the highest I2V Subject, I2V Background, VQAScore, and VBL Subject scores, together with the lowest aesthetic drift, among the compared methods. It also obtains the second-lowest camera translation error and the second-highest Reference-DINO Patch score. These results support strong reference control, target-appearance preservation, text alignment, and temporal consistency over long rollouts. EdenLive 5B achieves the highest DOVER-Technical score and the second-highest VBL Aesthetic score, demonstrating strong visual quality.
In the pairwise assessment, EdenLive 14B and 5B obtain the highest and second-highest Elo ratings, respectively, in all five judged dimensions.

\begin{table}[!htb]
\centering
\caption{\textbf{Long-horizon quantitative comparison.} AgentGarten, StreamCWM, and the autoregressive 5B and 14B configurations of EdenLive are evaluated across five dimensions, complemented by VLM-based pairwise assessment.}
\label{tab:eval-long}
\begingroup
\definecolor{edenevalbg}{HTML}{F2EDDE}
\fontsize{9}{11}\selectfont
\setlength{\tabcolsep}{3pt}
\renewcommand{\arraystretch}{1.20}
\setlength{\aboverulesep}{2pt}
\setlength{\belowrulesep}{2pt}
\begin{tabular*}{\linewidth}{@{\extracolsep{\fill}}>{\raggedright\arraybackslash}p{72pt}lrr>{\columncolor{edenevalbg}}r>{\columncolor{edenevalbg}[\tabcolsep][0pt]}r@{}}
\toprule
\textbf{Dimension} & \textbf{Metric} & \shortstack{AgentGarten} & \shortstack{StreamCWM} & \shortstack{\bfseries EdenLive 5B} & \shortstack{\bfseries EdenLive 14B} \\
\midrule
\multirow{3}{72pt}{\raggedright\bfseries\textcolor{vastmuted}{\shortstack[l]{Reference\\control}}} & Camera Rotation Error ($^{\circ}$) $\downarrow$ & \underline{12.23988} & 19.25996 & 12.71493 & \textbf{11.60634} \\
 & Camera Translation Error $\downarrow$ & \textbf{0.15169} & 0.23013 & 0.20645 & \underline{0.18507} \\
 & Reference-DINO Patch $\uparrow$ & \textbf{0.93466} & 0.86020 & 0.90893 & \underline{0.93038} \\
\midrule
\multirow{2}{72pt}{\raggedright\bfseries\textcolor{vastmuted}{\shortstack[l]{First-frame\\consistency}}} & I2V Subject $\uparrow$ & 0.93756 & 0.91277 & \underline{0.93950} & \textbf{0.94649} \\
 & I2V Background $\uparrow$ & 0.94899 & 0.93066 & \underline{0.95575} & \textbf{0.95691} \\
\midrule
\textcolor{vastmuted}{\bfseries Text alignment} & VQAScore $\uparrow$ & 0.78072 & 0.78125 & \underline{0.79790} & \textbf{0.80361} \\
\midrule
\multirow{2}{72pt}{\raggedright\bfseries\textcolor{vastmuted}{\shortstack[l]{Temporal\\consistency}}} & VBL Subject $\uparrow$ & 0.95899 & 0.96008 & \underline{0.96199} & \textbf{0.96404} \\
 & Aesthetic Drift $\downarrow$ & 0.04859 & 0.05477 & \underline{0.04311} & \textbf{0.04186} \\
\midrule
\multirow{2}{72pt}{\raggedright\bfseries\textcolor{vastmuted}{\shortstack[l]{Visual\\quality}}} & DOVER-Technical $\uparrow$ & \underline{9.80891} & 9.05039 & \textbf{9.93847} & 9.42643 \\
 & VBL Aesthetic $\uparrow$ & 0.55307 & \textbf{0.58448} & \underline{0.58085} & 0.55882 \\
\specialrule{0.8pt}{4pt}{3pt}
\multicolumn{6}{@{}l@{}}{\rule[-2pt]{0pt}{15pt}\textbf{\color{vastink}VLM-based Pairwise Evaluation}} \\
\specialrule{0.8pt}{3pt}{3pt}
\multirow{5}{72pt}{\raggedright\bfseries\textcolor{vastmuted}{\shortstack[l]{VLM judge\\(Elo $\uparrow$)}}} & Reference Control & 1495.30 & 1226.85 & \underline{1573.50} & \textbf{1704.35} \\
 & First-Frame Consistency & 1442.02 & 1299.00 & \underline{1560.64} & \textbf{1698.34} \\
 & Physical Plausibility & 1471.42 & 1268.76 & \underline{1545.62} & \textbf{1714.20} \\
 & Visual Quality & 1481.20 & 1226.68 & \underline{1579.45} & \textbf{1712.67} \\
 & Leakage Avoidance & 1464.04 & 1500.99 & \underline{1509.71} & \textbf{1525.26} \\
\bottomrule
\end{tabular*}
\par\vspace{5pt}
\begin{minipage}{\linewidth}
\footnotesize\raggedright
$\uparrow$/$\downarrow$ indicate higher/lower is better.
Bold and underlined values indicate the best and second-best results, respectively.
\end{minipage}
\endgroup
\end{table}

\begin{figure}[H]
  \centering
  \setlength{\parskip}{0pt}
  \captionsetup{skip=4pt}
  \includegraphics[width=\linewidth,trim=6bp 6bp 6bp 4bp,clip]{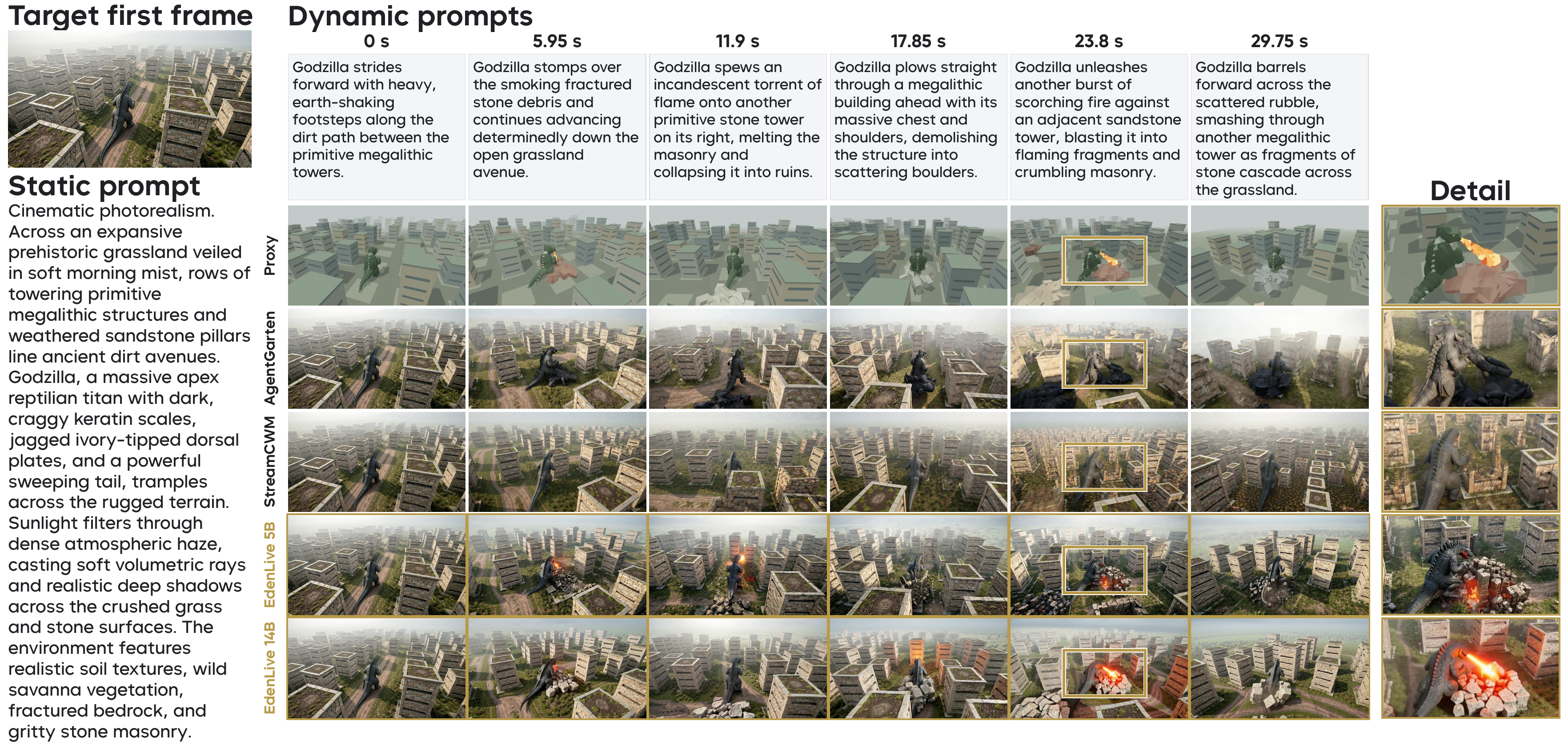}\par
  \vspace{3pt}\nointerlineskip
  \includegraphics[width=\linewidth,trim=6bp 6bp 6bp 4bp,clip]{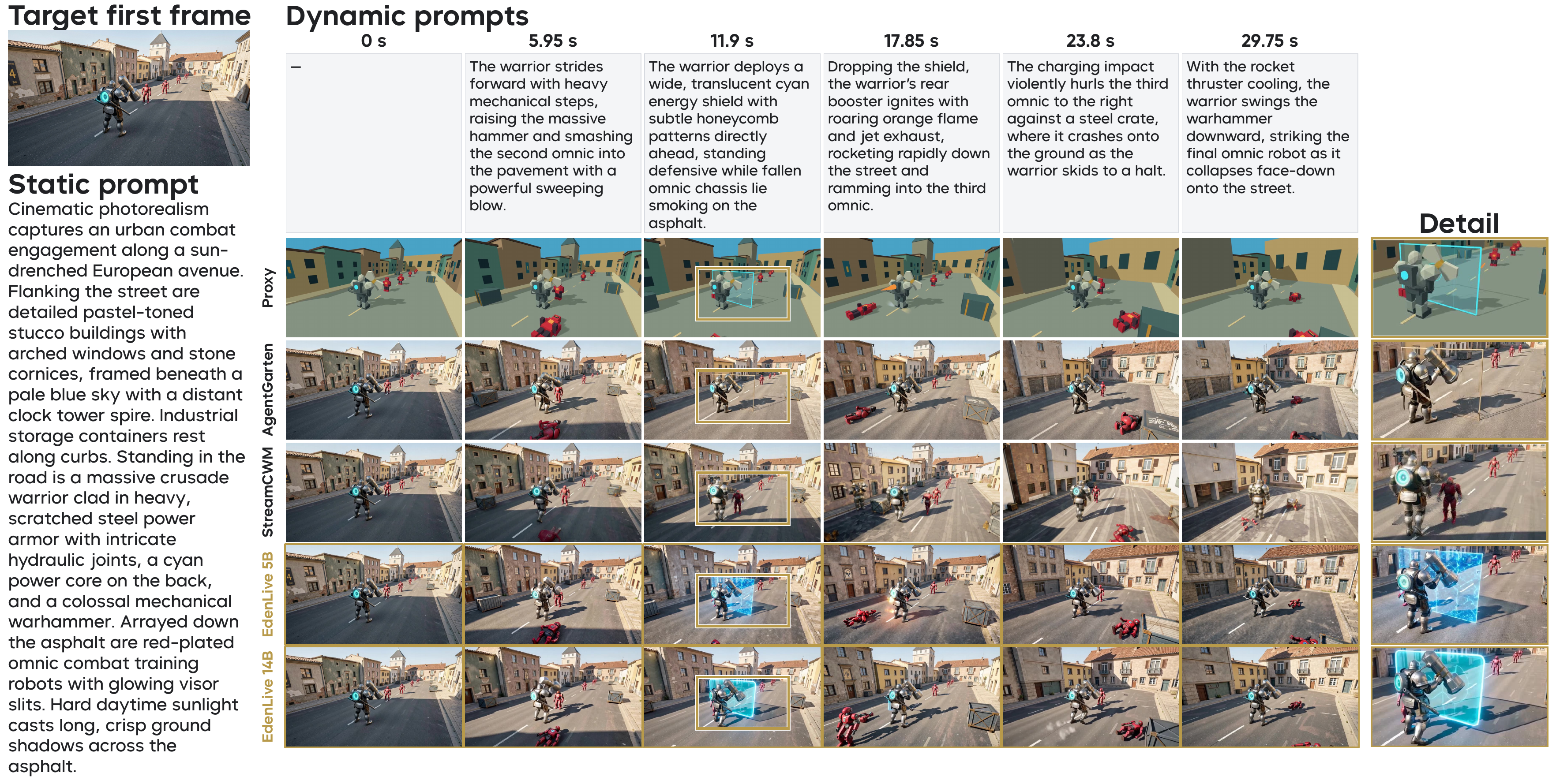}
  \caption{Long-horizon qualitative comparison: megalithic destruction (top) and armored warrior (bottom). Each panel shows the target first frame and static prompt on the left, with dynamic prompts above temporally aligned proxy and model outputs. EdenLive 5B and 14B occupy the bottom two rows.}
  \label{fig:eval-long}
\end{figure}

\clearpage
\cref{fig:eval-long} compares long-horizon generation results. In the megalithic-destruction scene, EdenLive depicts flames and building debris around the subject. In the armored-warrior scene, both EdenLive configurations generate a cyan energy shield, and the 5B model additionally depicts thruster flames. These examples illustrate EdenLive's ability to render local interaction details while preserving the appearance of the subject and scene over long rollouts.

\clearpage
\begingroup
\setlength{\intextsep}{4pt}
\setlength{\parskip}{3pt plus 1pt}
\titlespacing*{\paragraph}{0pt}{6pt plus 1pt}{.7em}
\captionsetup[table]{skip=4pt}
\subsection{Runtime Performance}
\label{sec:runtime-results}

\paragraph{Measurement protocol.}
We evaluate the optimized inference system described in \cref{sec:inference} on NVIDIA H100 GPUs, and compare it with AgentGarten~\citep{chi2026agentgarten}, StreamRender-H3~\citep{streamrenderh3_2026,li2026solvideoinferenceengine}, and StreamCWM~\citep{liao2026streamingcwm}. All methods use the same approximately thirty-second offline proxy inputs and random seed. After warmup, we time each request from model-side condition processing until all generated RGB frames are available in CPU memory. This includes condition encoding, generation, decoding, and host transfer; proxy rendering, offline preprocessing, video-file encoding, and network transmission are outside the timed interval. Inference throughput is $\mathrm{FPS}=N/T$, where $N$ is the total number of newly generated frames across timed requests and $T$ is their total elapsed time in seconds.

\begin{table}[H]
\centering
\caption{\textbf{Inference throughput on NVIDIA H100 GPUs after warmup.}}
\label{tab:eval-runtime}
\begingroup
\small
\setlength{\tabcolsep}{5pt}
\renewcommand{\arraystretch}{1.0}
\begin{tabular*}{\linewidth}{@{\extracolsep{\fill}}lrrrr@{}}
\toprule
\textbf{Method} & \textbf{Resolution} & \shortstack{\textbf{H100}\\\textbf{GPUs}} & \shortstack{\textbf{Latent frames}\\\textbf{per chunk}} & \shortstack{\textbf{Inference}\\\textbf{throughput (FPS)}} \\
\midrule
EdenLive 5B & $832\times480$ & 1 & 3 & 73.52 \\
EdenLive 5B & $1280\times704$ & 1 & 3 & 29.80 \\
EdenLive 14B & $832\times480$ & 8 & 3 & 26.76 \\
\midrule
AgentGarten & $832\times480$ & 1 & 4 & 36.14 \\
StreamRender-H3 & $1344\times768$ & 8 & $9\rightarrow3/2$ & 2.56 \\
StreamCWM & $1344\times768$ & $7+1$ & 5 & 1.69 \\
\bottomrule
\end{tabular*}
\par\vspace{3pt}
\begin{minipage}{\linewidth}
\footnotesize\raggedright\color{vastmuted}
$9\rightarrow3/2$: nine latent frames initially, then alternating chunks of three and two.
$7+1$: seven sampling GPUs and one conditioning/codec GPU.
Baseline geometry and semantic maps are precomputed; EdenLive's reference encoding is timed.
EdenLive and AgentGarten use fast streaming decoding; StreamCWM uses full-video decoding and CPU offload, with transfers included in timing.
\end{minipage}
\endgroup
\end{table}

\paragraph{Inference throughput.}
\cref{tab:eval-runtime} summarizes the measured configurations. On a single H100, EdenLive 5B achieves 73.52 FPS at $832\times480$ and 29.80 FPS at $1280\times704$. EdenLive 14B achieves 26.76 FPS at $832\times480$ on eight H100s. All three configurations exceed 24 FPS in model-side inference throughput. With further optimization, the 5B model additionally supports real-time inference on a single consumer GPU, the NVIDIA RTX 5090.

\paragraph{Latency and memory.}
\cref{tab:eval-runtime-diagnostics} reports EdenLive's runtime diagnostics.
Generation throughput excludes condition processing. First-frame/chunk
latency measures the time from request start until the first frame/complete chunk is available
in CPU memory; inter-chunk gap P95 measures the 95th percentile of intervals
between successive chunk completions. The real-time factor (RTF) is request
time divided by playback duration. Memory figures report peak allocated
and reserved memory per GPU.

\begin{table}[H]
\centering
\caption{\textbf{Warm latency, throughput, and memory usage of EdenLive.} All configurations use three latent frames per chunk, four sampling steps, and LightTAE decoding.}
\label{tab:eval-runtime-diagnostics}
\begingroup
\small
\setlength{\tabcolsep}{5pt}
\renewcommand{\arraystretch}{1.0}
\begin{tabular*}{\linewidth}{@{\extracolsep{\fill}}lrrr@{}}
\toprule
\textbf{Metric} & \shortstack{\textbf{5B} (1 H100)\\$832\times480$} & \shortstack{\textbf{5B} (1 H100)\\$1280\times704$} & \shortstack{\textbf{14B} (8 H100s)\\$832\times480$} \\
\midrule
Generation throughput (FPS) & 80.68 & 31.04 & 28.81 \\
Inference throughput (FPS) & 73.52 & 29.80 & 26.76 \\
First-frame latency (ms) & 826.36 & 1161.79 & 1714.00 \\
First-chunk latency (ms) & 826.38 & 1161.81 & 1714.02 \\
Inter-chunk gap P95 (ms) & 148.24 & 391.54 & 429.90 \\
RTF & 0.2172 & 0.5359 & 0.5966 \\
Peak allocated (GiB) & 28.53 & 36.78 & 50.83 \\
Peak reserved (GiB) & 29.34 & 38.94 & 60.67 \\
\bottomrule
\end{tabular*}
\endgroup
\end{table}

\FloatBarrier
\endgroup
\clearpage

\subsection{Effect of Encoder Fine-Tuning}
\label{sec:ablations}

\paragraph{Encoder transfer to image generation.}
We train two matched FLUX.2 Klein Base 9B~\citep{blackforestlabs2026flux2klein} generators on the same dataset of unpaired images, using features from either the original DINOv3 encoder (Pretrained) or the fine-tuned encoder (Fine-tuned); both encoders remain frozen. We evaluate the models on coarse--fine image pairs collected from separate sources.
Coarse inputs test cross-domain transfer, while fine inputs provide a reconstruction control. \cref{tab:image-encoder-ablation} reports DreamSim~\citep{fu2023dreamsim} distance to the paired fine image and CLIP-T cosine similarity using CLIP ViT-L/14~\citep{radford2021learning}.

\begin{table}[H]
  \centering
  \small
  \caption{Image encoder ablation on held-out pairs. Coarse conditioning tests cross-domain transfer; fine conditioning measures reconstruction. Both generators keep their conditioning encoders frozen.}
  \label{tab:image-encoder-ablation}
  \begin{tabular*}{\linewidth}{@{\extracolsep{\fill}}lrrrr@{}}
    \toprule
    & \multicolumn{2}{c}{Coarse input} & \multicolumn{2}{c}{Fine input} \\
    \cmidrule(lr){2-3} \cmidrule(l){4-5}
    Frozen encoder & DreamSim $\downarrow$ & CLIP-T $\uparrow$ & DreamSim $\downarrow$ & CLIP-T $\uparrow$ \\
    \midrule
    Pretrained & 0.5134 & 0.2214 & \textbf{0.1049} & 0.2976 \\
    Fine-tuned & \textbf{0.3675} & \textbf{0.3061} & 0.3344 & \textbf{0.3091} \\
    \bottomrule
  \end{tabular*}
\end{table}

\begin{figure}[H]
  \centering
  \includegraphics[width=\linewidth]{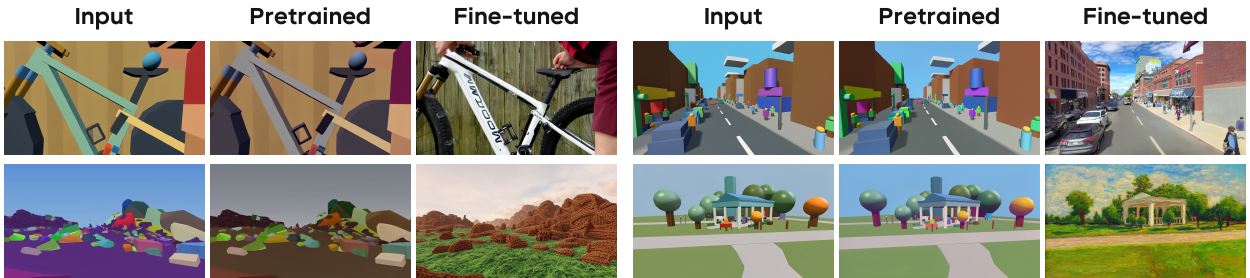}
  \caption{Image generation from coarse inputs: input, Pretrained output, and Fine-tuned output (left to right), using the same prompt and seed.}
  \label{fig:image-encoder-ablation}
\end{figure}

With coarse conditioning, encoder fine-tuning reduces DreamSim distance from 0.5134 to 0.3675 and increases CLIP-T from 0.2214 to 0.3061. \cref{fig:image-encoder-ablation} illustrates this transfer across object close-ups, stylized landscapes, and street scenes. With fine conditioning, DreamSim distance increases from 0.1049 to 0.3344, consistent with the intended suppression of source-appearance information in the conditioning features.

\begin{figure}[!htbp]
  \centering
  \includegraphics[width=\linewidth]{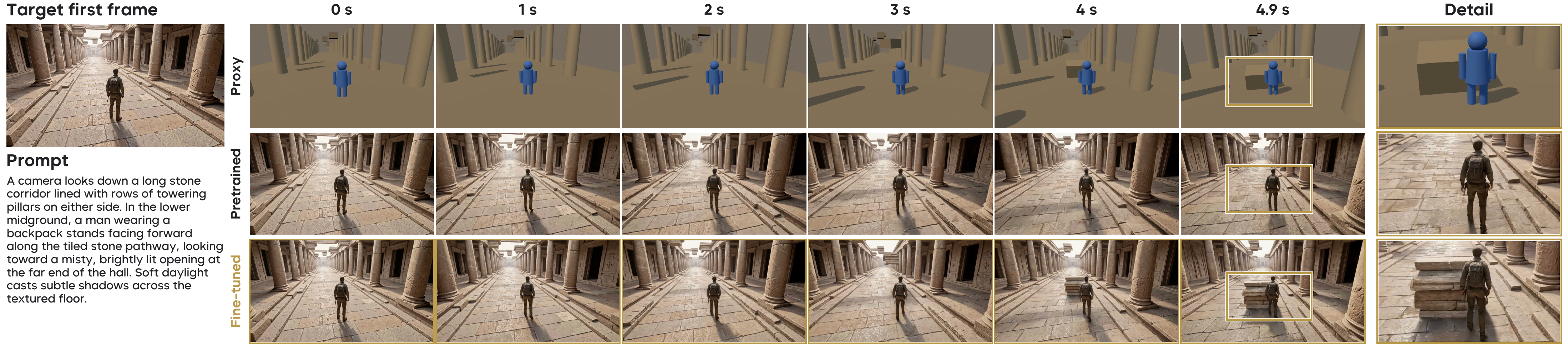}
  \par\vspace{3pt}
  \includegraphics[width=\linewidth]{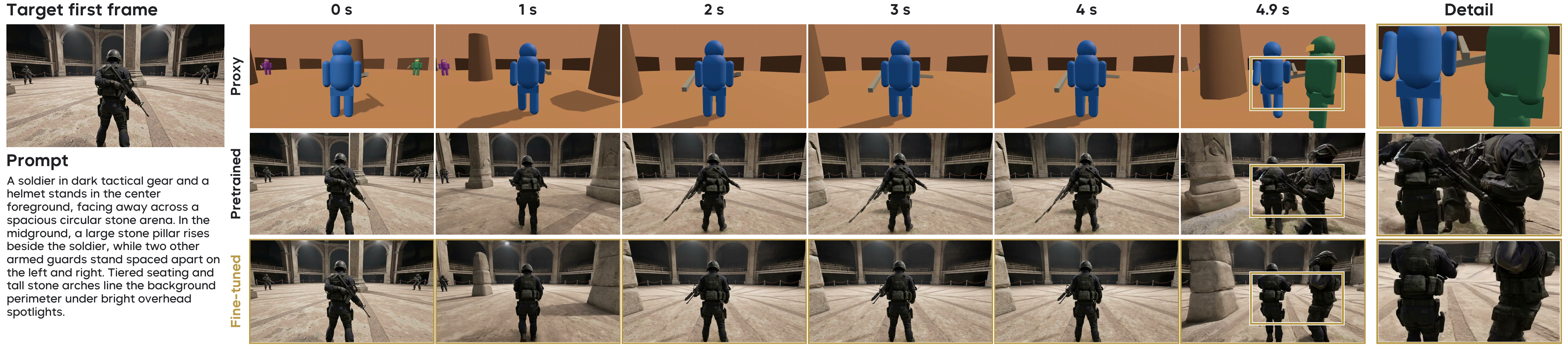}
  \caption{Structural fidelity with different conditioning encoders on the collapsing-temple (upper) and third-person melee (lower) examples. Each example shows the target first frame and prompt on the left, followed by sampled frames from the proxy, Pretrained, and Fine-tuned (top to bottom). The rightmost column enlarges the highlighted region of the final sampled frame.}
  \label{fig:video-encoder-ablation}
\end{figure}

\paragraph{Effect on video generation.}
We compare two 5B configurations conditioned on Pretrained and Fine-tuned DINOv3 features, using the same sampling settings.
\cref{fig:video-encoder-ablation} illustrates structural fidelity under coarse reference conditioning. In the collapsing-temple example, Pretrained omits the stone obstacle appearing in the proxy, whereas Fine-tuned retains an obstacle in front of the character. In the melee example, Pretrained produces intertwined limb and equipment structures where the characters meet; Fine-tuned maintains more distinct character silhouettes in the same region.

\begin{figure}[H]
  \centering
  \includegraphics[width=\linewidth]{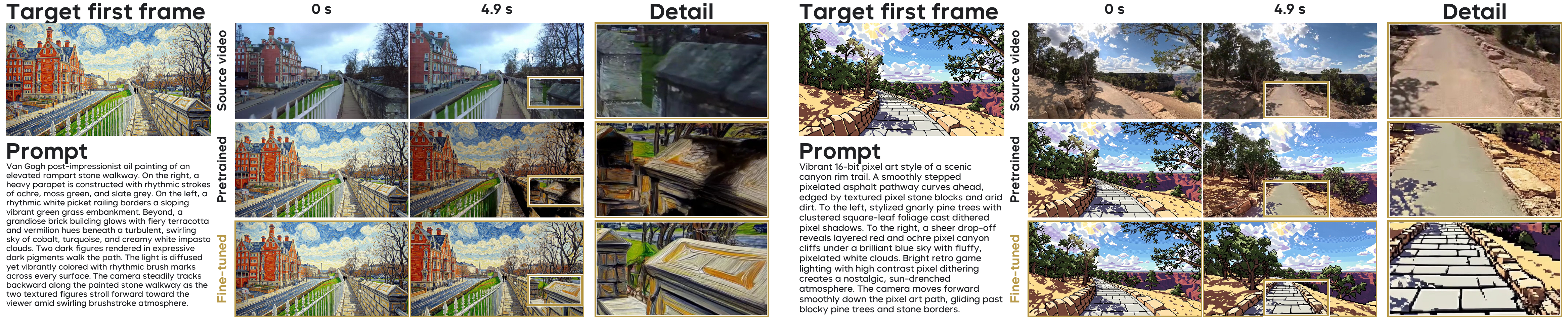}
  \caption{Fine-to-fine style transfer with different conditioning encoders.}
  \label{fig:fine-to-fine-encoder-ablation}
\end{figure}

\begin{samepage}
We also compare Pretrained and Fine-tuned in fine-to-fine style transfer, using a photorealistic source video for motion conditioning and a stylized target first frame with a text prompt to specify appearance. \cref{fig:fine-to-fine-encoder-ablation} illustrates source-appearance leakage and style drift in Pretrained: the oil-painted wall develops dark, mixed textures, while the pixel-art walkway loses its paving pattern and approaches the smooth surface of the source video. Fine-tuned better preserves the target painting and pixel-art appearance in these examples.
\par
\end{samepage}

\FloatBarrier

\section{Applications}
\label{sec:applications}

We demonstrate EdenLive in interactive gaming, appearance exploration
for scenes and animations, video re-rendering and stylization, and
embodied data augmentation.

\subsection{Real-Time Previews of Agent-Built Games}
\label{sec:game-agent}

EdenLive delegates the evolution of the world state to an upstream program and only synthesizes the visuals, and playable graybox games provide a natural testbed for this design: their programs maintain explicit game state, while their coarse geometry allows coding agents to build them rapidly without detailed assets or rendering effects and still yields a reference stream suitable for conditioning. We first introduce EdenGolem, an agent skill that equips a coding agent to convert natural-language gameplay descriptions into playable 3D graybox games, and then demonstrate real-time interactive rendering and appearance control through the target first frame.

\begin{figure}[H]
  \centering
  \includegraphics[width=\linewidth]{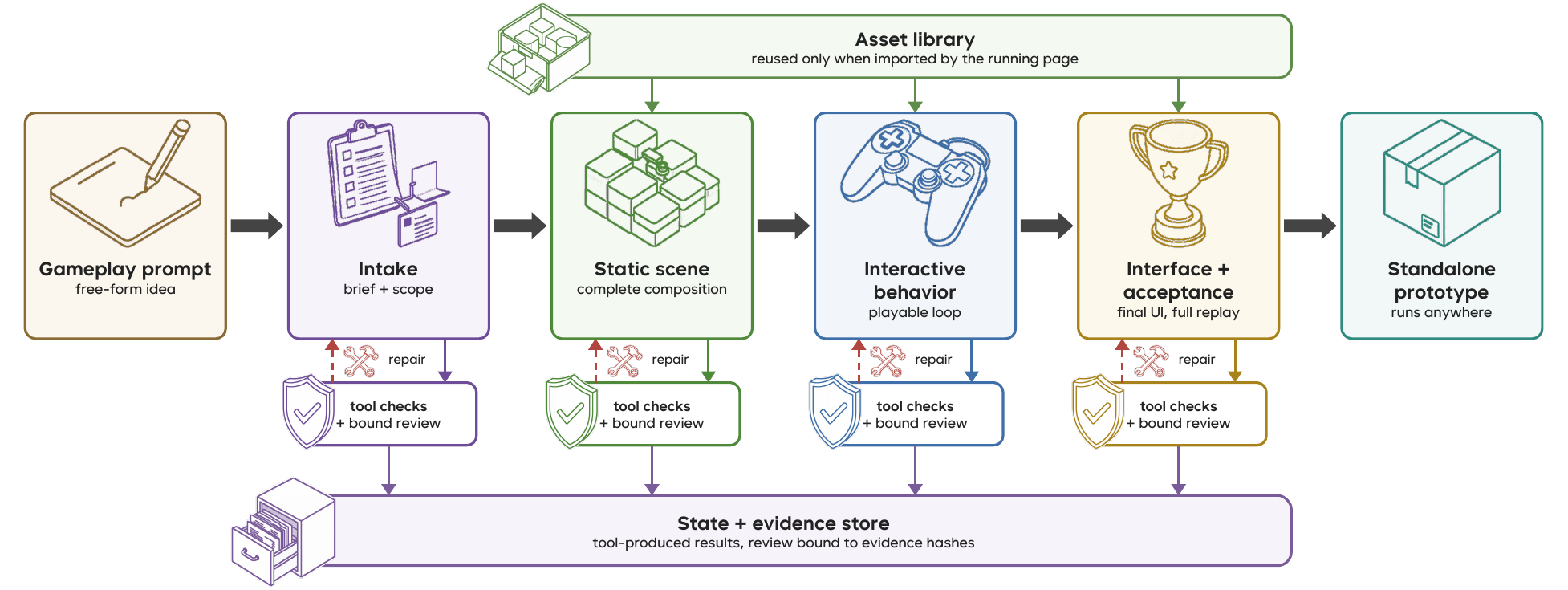}
  \caption{\textbf{Overview of EdenGolem.} Four stages progressively turn a gameplay description into a standalone, playable graybox game. Each stage must pass tool checks and a bound review before the next begins, with failed checks triggering repair within that stage; all results are recorded in a shared evidence store.}
  \label{fig:graybox-agent}
\end{figure}

\paragraph{EdenGolem.}
\emph{EdenGolem} guides a coding agent to turn a natural-language
gameplay description into a standalone, playable 3D graybox game
(\cref{fig:graybox-agent}). It creates the upstream program that responds
to player input and supplies visual references to EdenLive. Using
stage-specific instructions and reusable graybox assets, the coding agent
progressively builds the same game through four stages:
\begin{itemize}
  \item \textbf{Intake} defines what the game should do: its mechanics,
  key parameters, win/loss conditions, and scene theme.
  \item \textbf{Static scene} builds a viewable graybox scene containing
  the environment, characters, and interactive objects.
  \item \textbf{Interactive behavior} combines controls, collisions,
  progression, and win/loss logic into a playable game.
  \item \textbf{Interface and acceptance} adds the player-facing
  interface and verifies complete playthroughs, win/loss outcomes,
  restarting, and standalone execution.
\end{itemize}
Three design choices make EdenGolem reliable. First, to ensure that completion is demonstrated rather than asserted, each stage must pass checks appropriate to its output before the next begins: interactive behavior is checked by running the game with real input and observing the resulting state, and the final stage checks the complete game as a whole. Second, to avoid unbounded repair loops and silent simplification of the request, failed checks trigger repairs within a fixed budget, and missing assets are replaced with simple primitives while the requested gameplay is preserved. Third, to generalize beyond familiar genres, we compose behavior from reusable capabilities such as locomotion, aiming, and timing rather than from genre labels, so that different combinations of mechanics share the same components.

\begin{figure}[H]
  \centering
  {\offinterlineskip
  \includegraphics[width=\dimexpr\linewidth/3\relax]{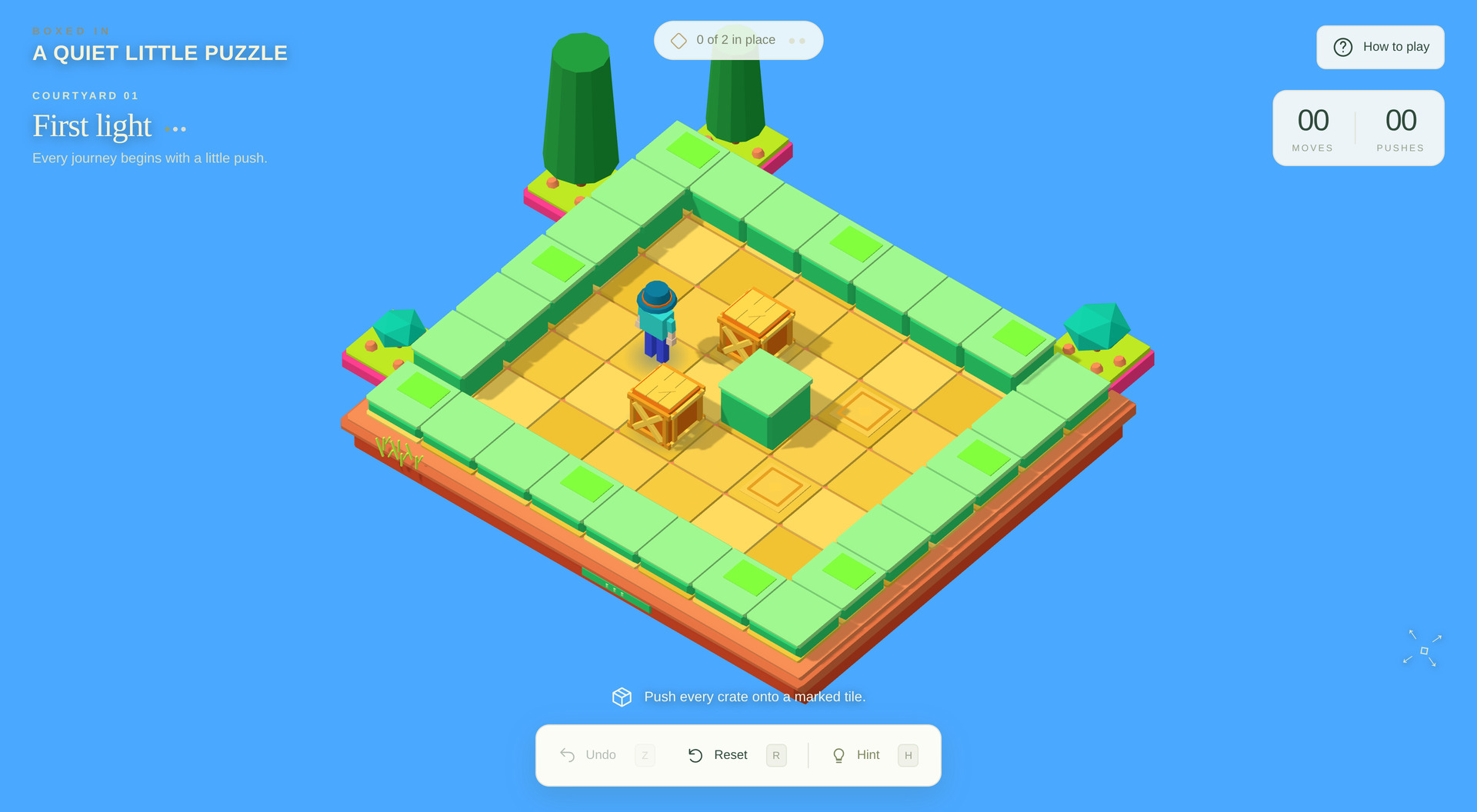}\includegraphics[width=\dimexpr\linewidth/3\relax]{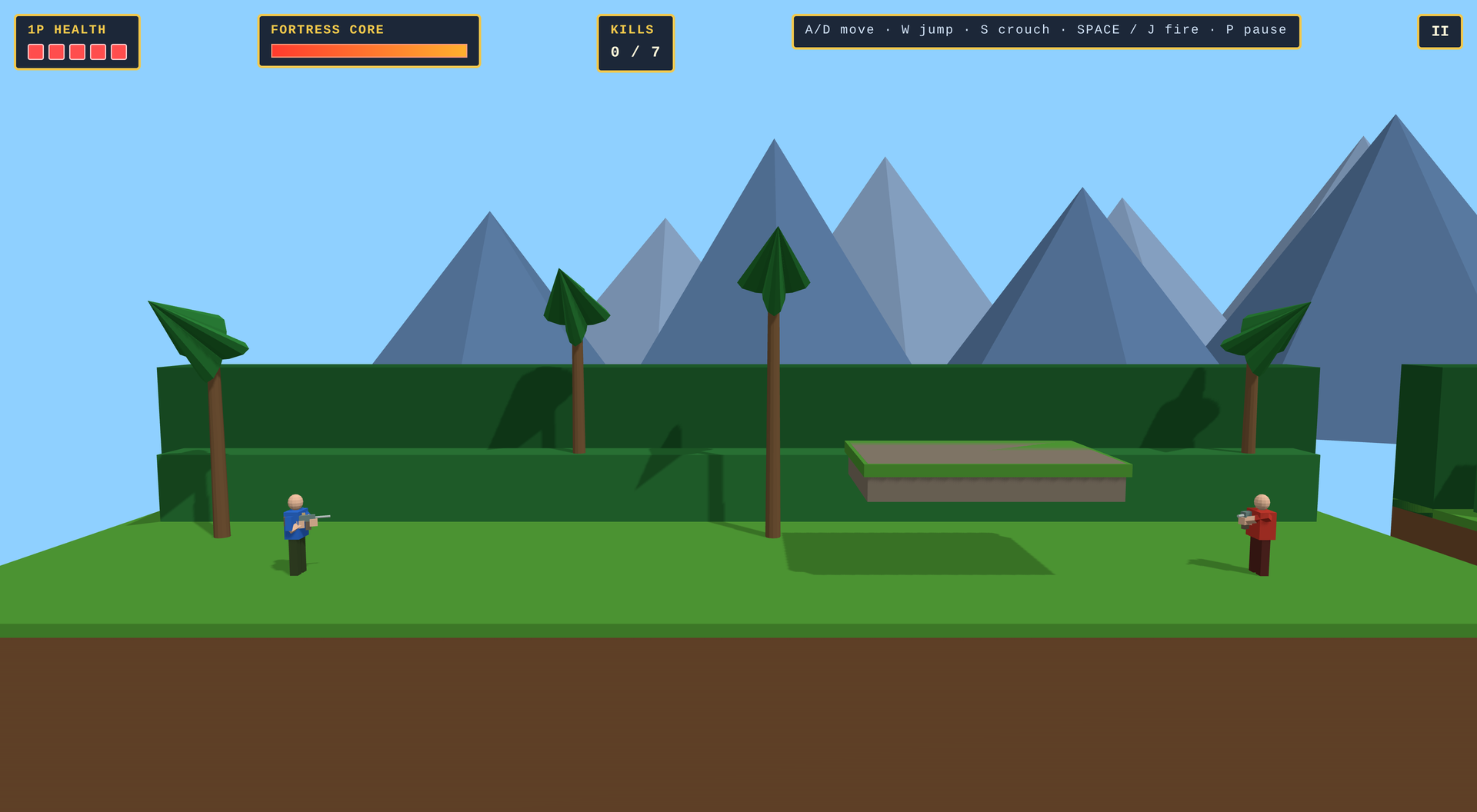}\includegraphics[width=\dimexpr\linewidth/3\relax]{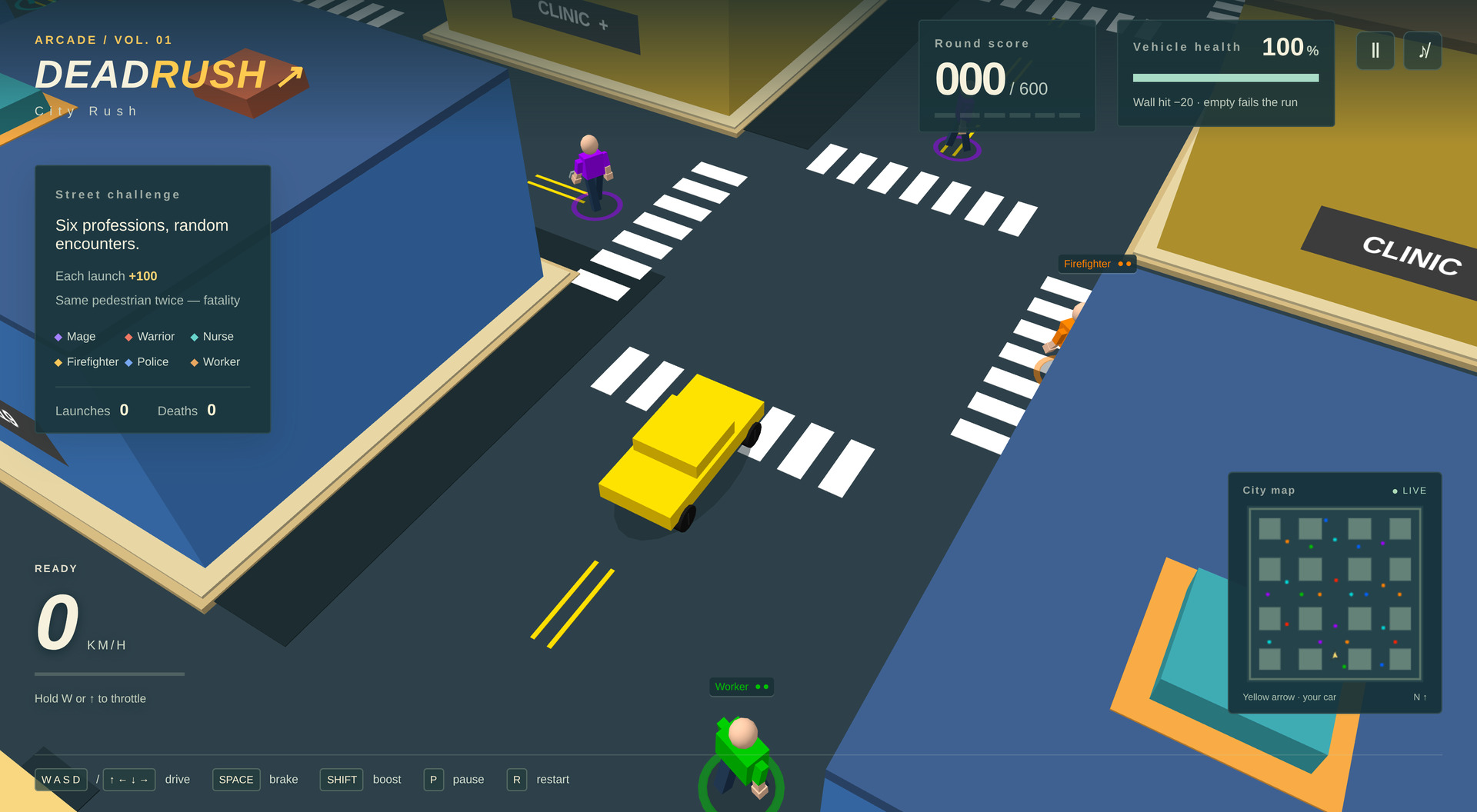}\par
  \includegraphics[width=\dimexpr\linewidth/3\relax]{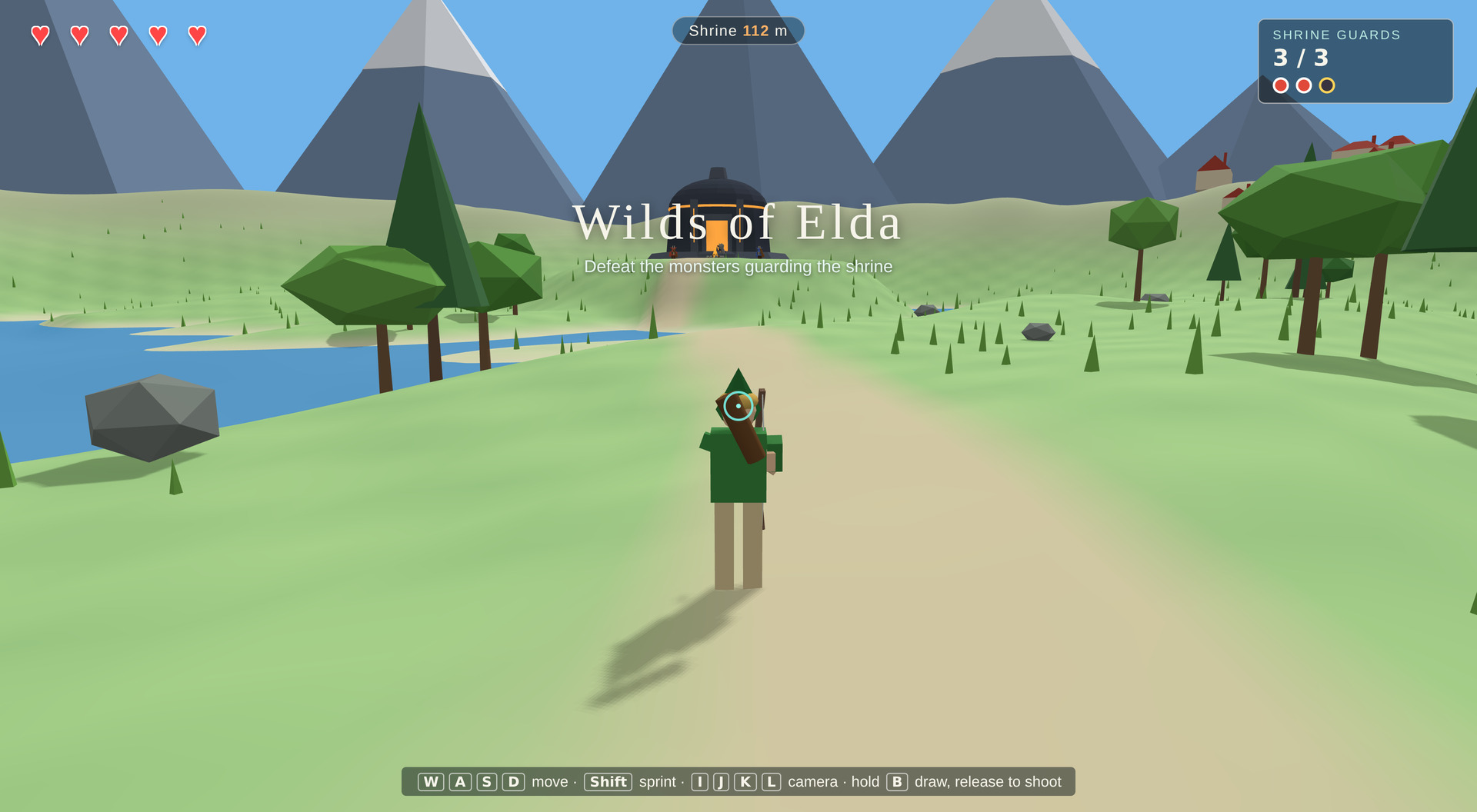}\includegraphics[width=\dimexpr\linewidth/3\relax]{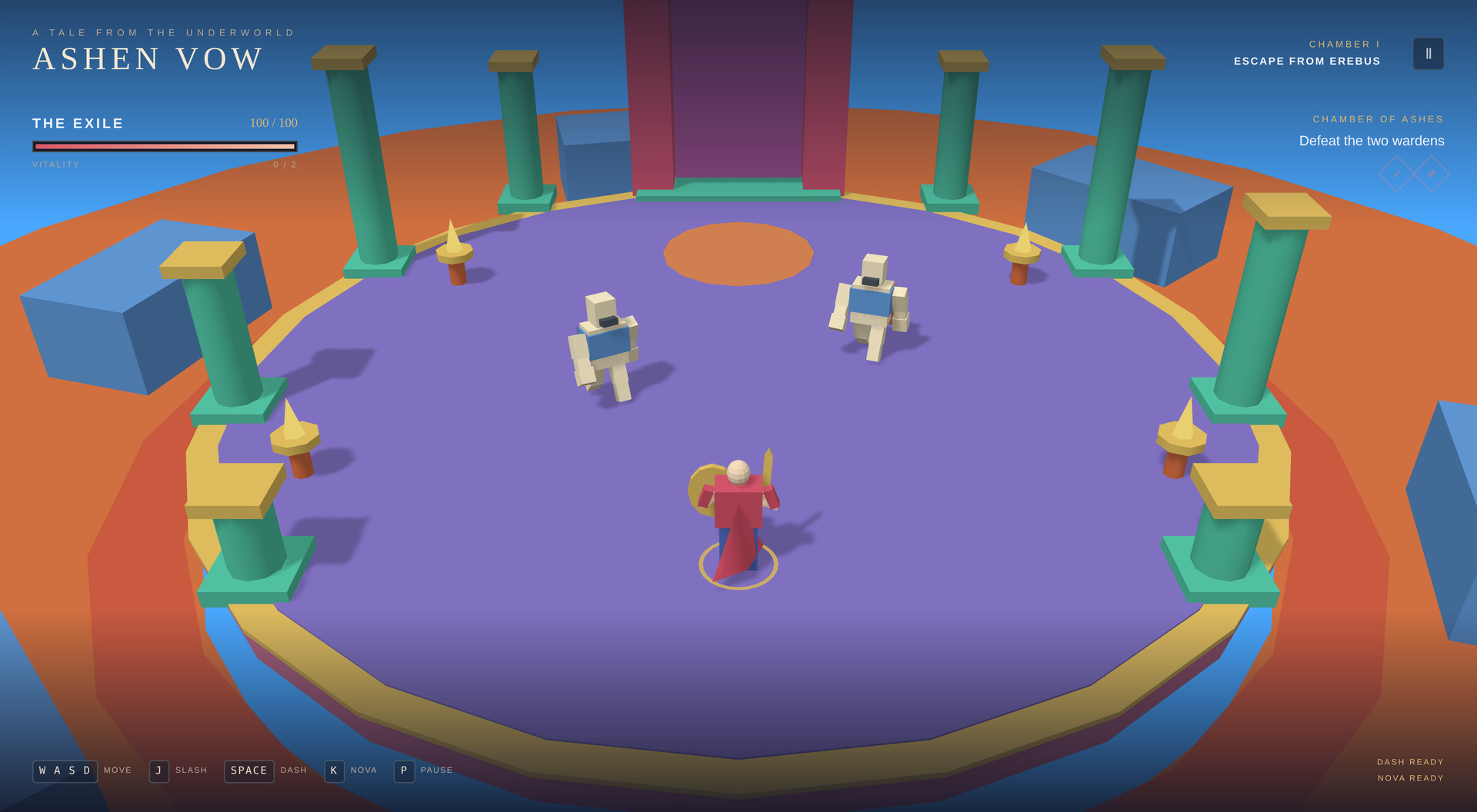}\includegraphics[width=\dimexpr\linewidth/3\relax]{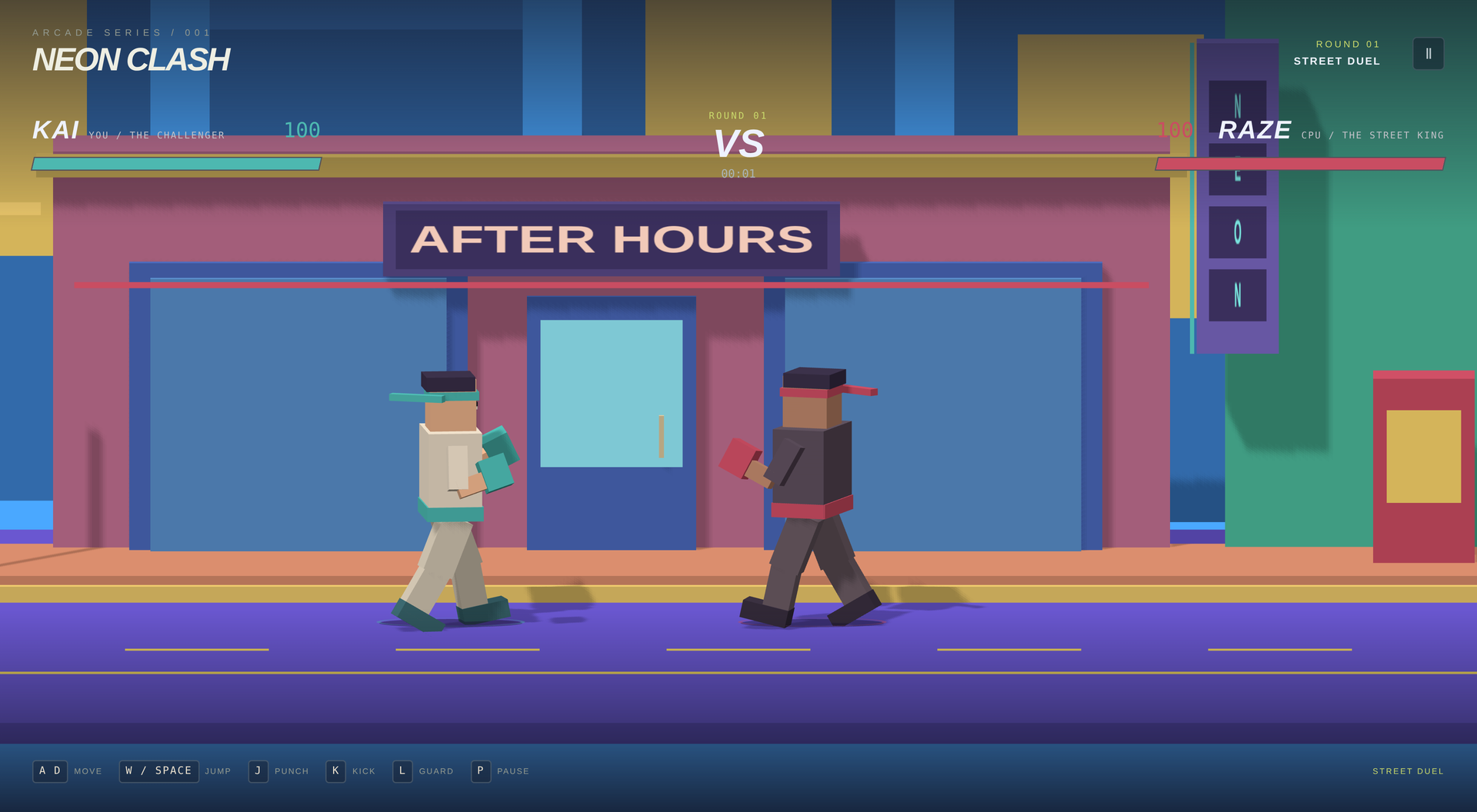}\par}
  \caption{\textbf{Games built by EdenGolem.} Playable graybox games generated from natural-language descriptions, spanning puzzle, shooting, driving, adventure, arena, and fighting mechanics.}
  \label{fig:graybox-games}
\end{figure}

\begin{figure}[H]
  \centering
  \includegraphics[width=\linewidth]{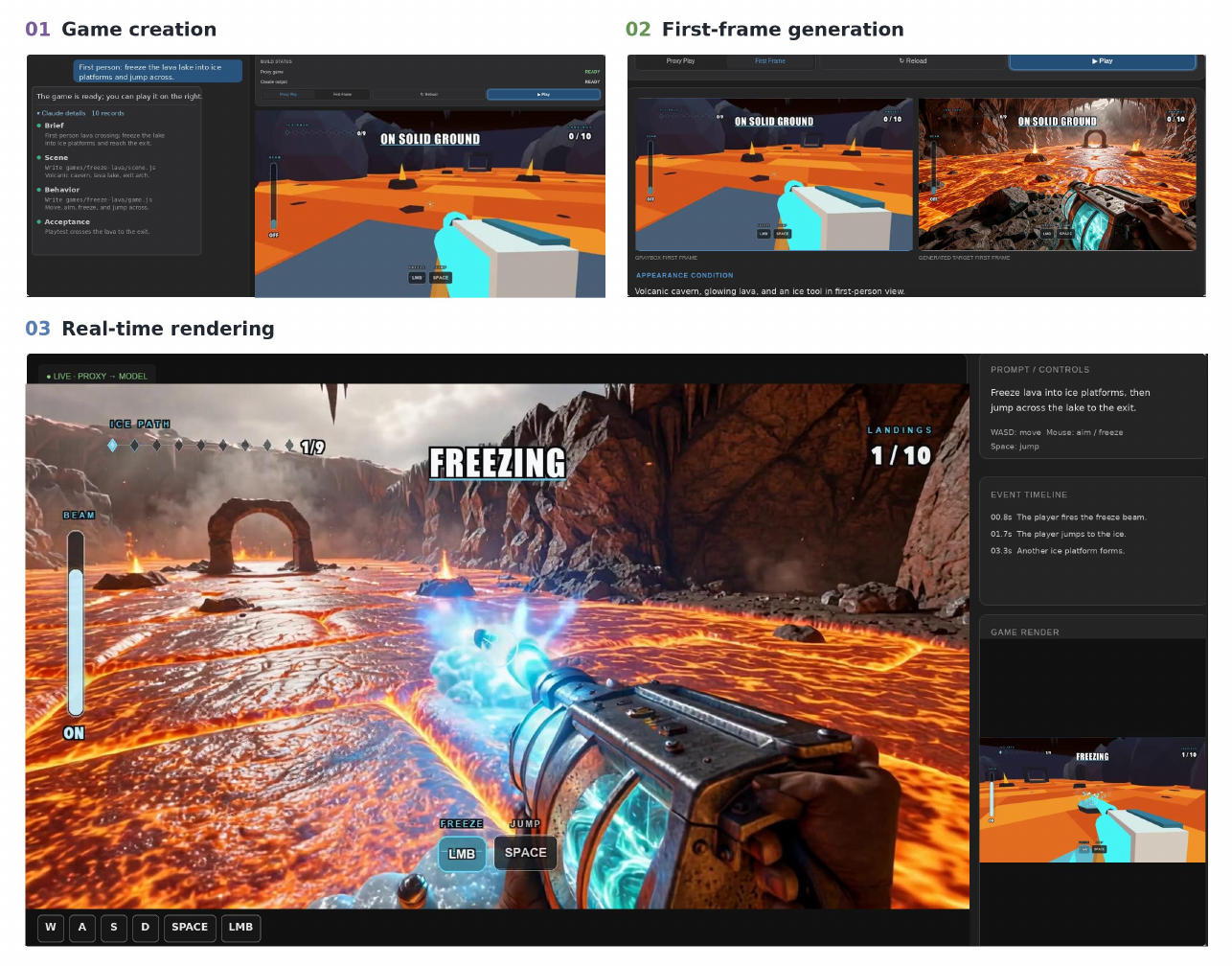}
  \caption{\textbf{Interactive game workbench.} From a gameplay description to a playable graybox, target-first-frame preparation, and real-time interactive rendering.}
  \label{fig:game-workbench}
\end{figure}

\paragraph{Integration with EdenLive.}
Games built by EdenGolem have coarse visuals but complete game logic (\cref{fig:graybox-games}): during play, the game program handles movement, collisions, and win/loss decisions. To connect a game to EdenLive, we supply its rendered graybox frames and short descriptions of gameplay events as the visual and text conditions of each chunk, from which, together with the target first frame, EdenLive generates the displayed video. \cref{fig:game-workbench} shows the workflow from game creation with EdenGolem and first-frame generation to live preview.

\begin{figure}[!htb]
  \centering
  {\offinterlineskip
  \includegraphics[width=\dimexpr\linewidth/3\relax]{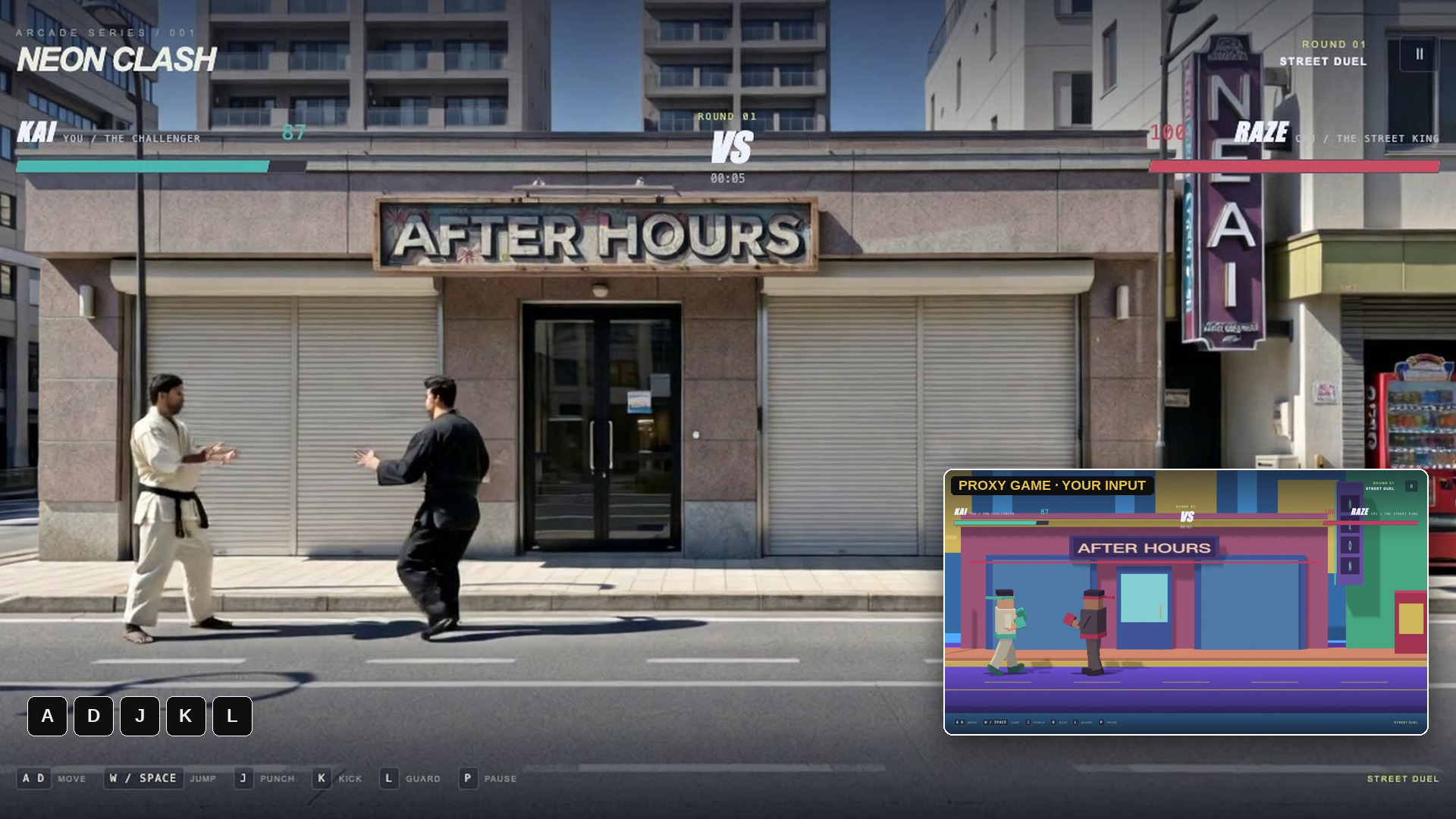}\includegraphics[width=\dimexpr\linewidth/3\relax]{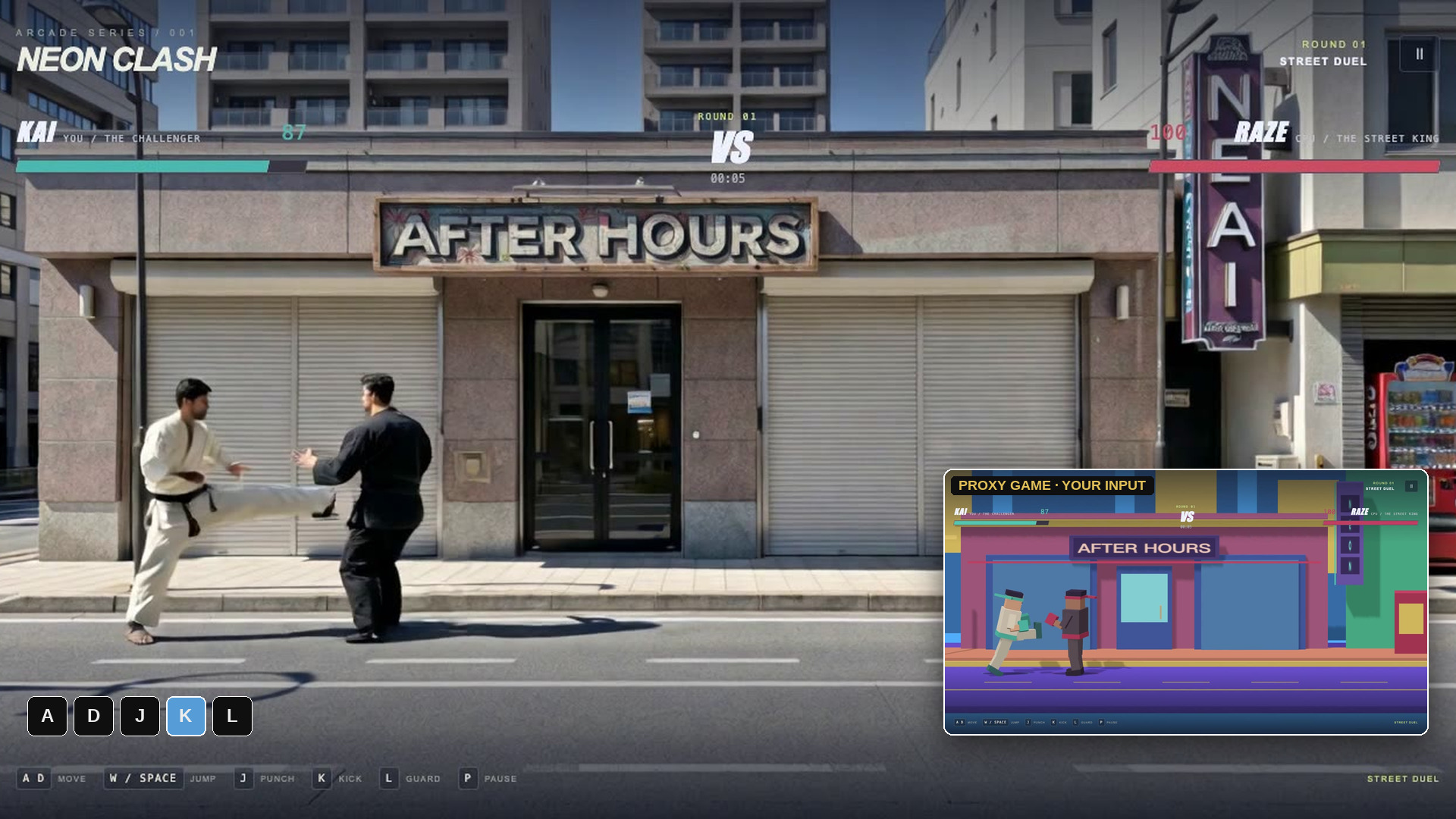}\includegraphics[width=\dimexpr\linewidth/3\relax]{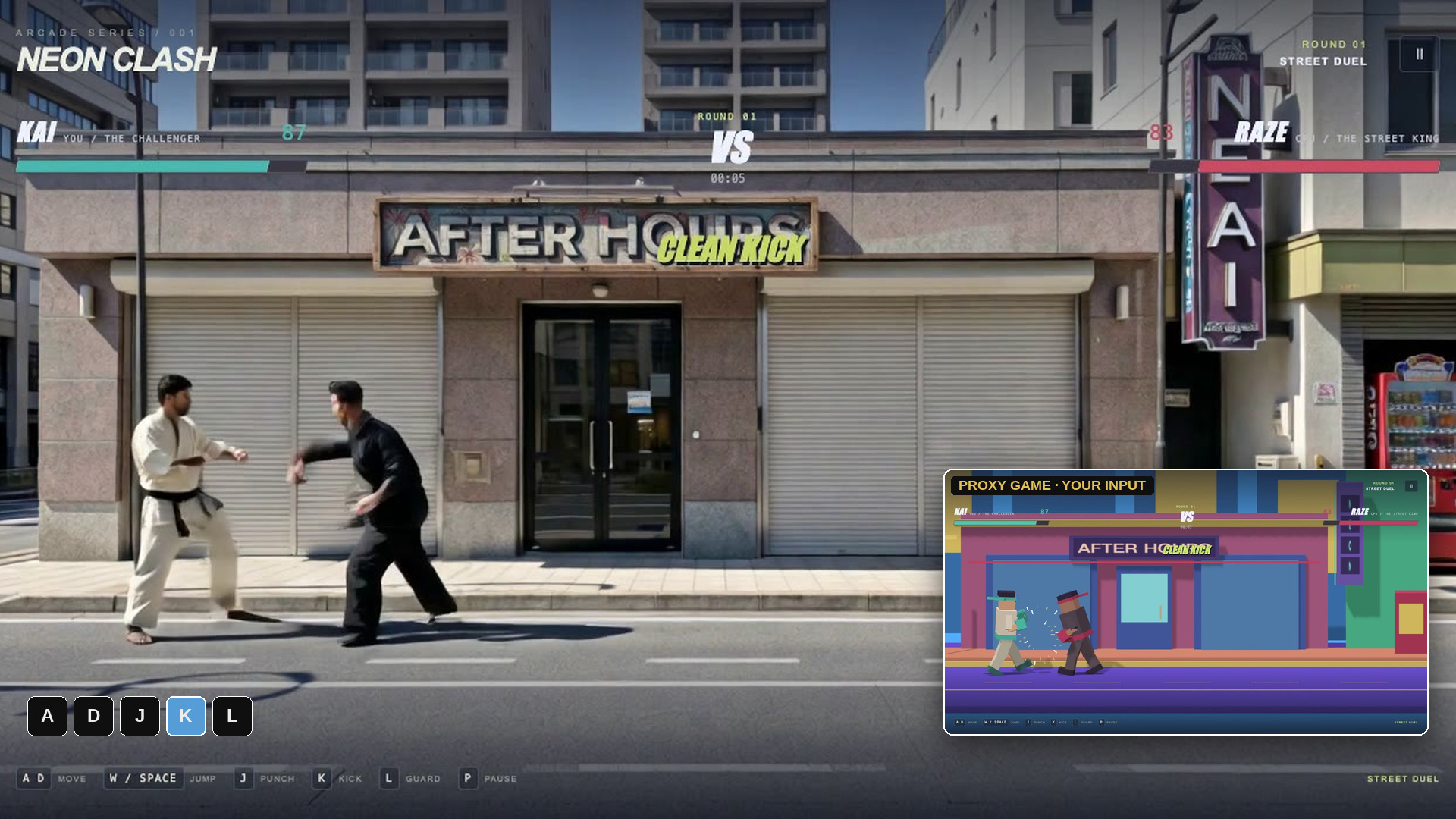}\par
  \vspace{3pt}
  \includegraphics[width=\dimexpr\linewidth/3\relax]{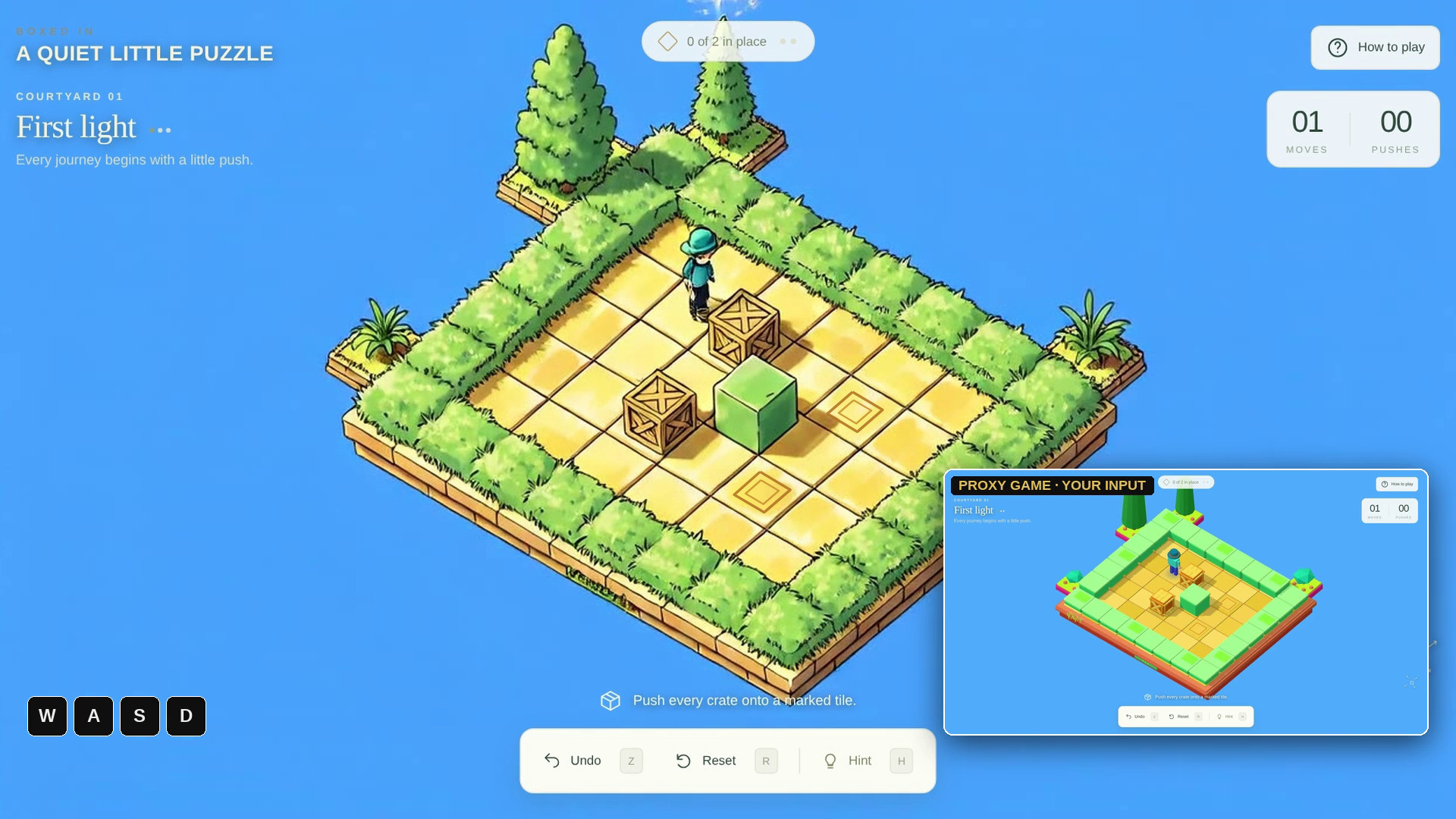}\includegraphics[width=\dimexpr\linewidth/3\relax]{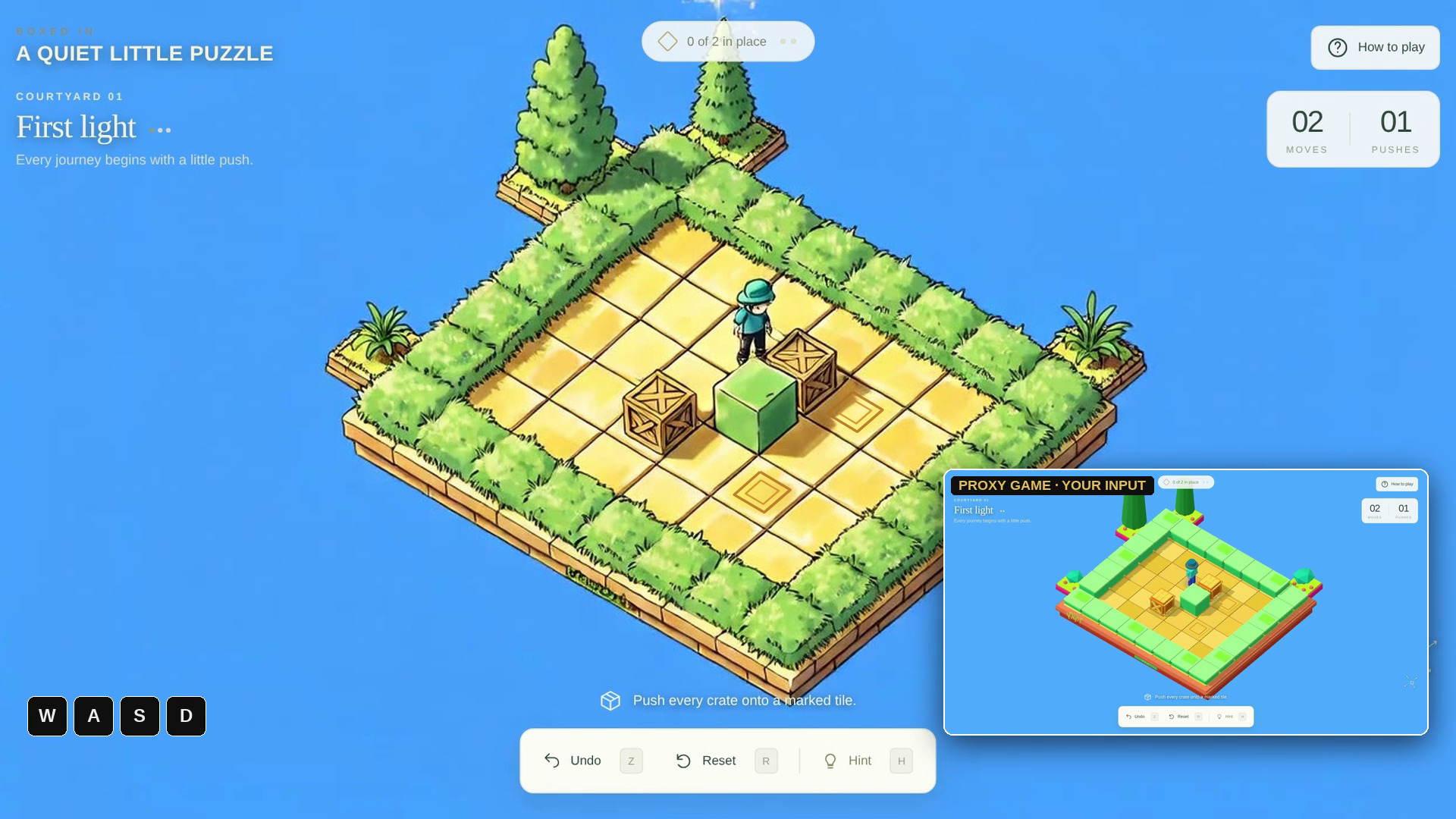}\includegraphics[width=\dimexpr\linewidth/3\relax]{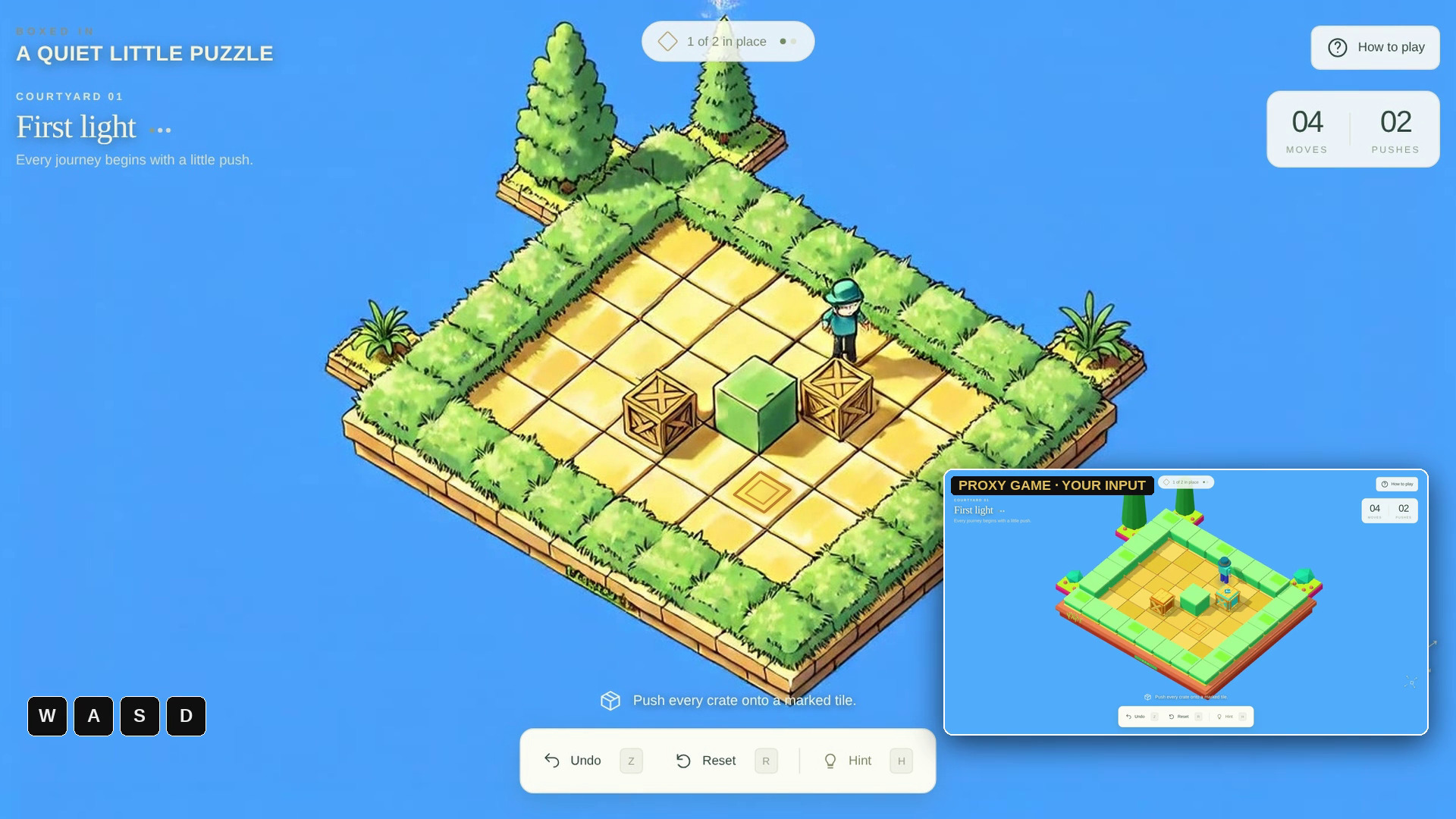}\par
  \vspace{3pt}
  \includegraphics[width=\dimexpr\linewidth/3\relax]{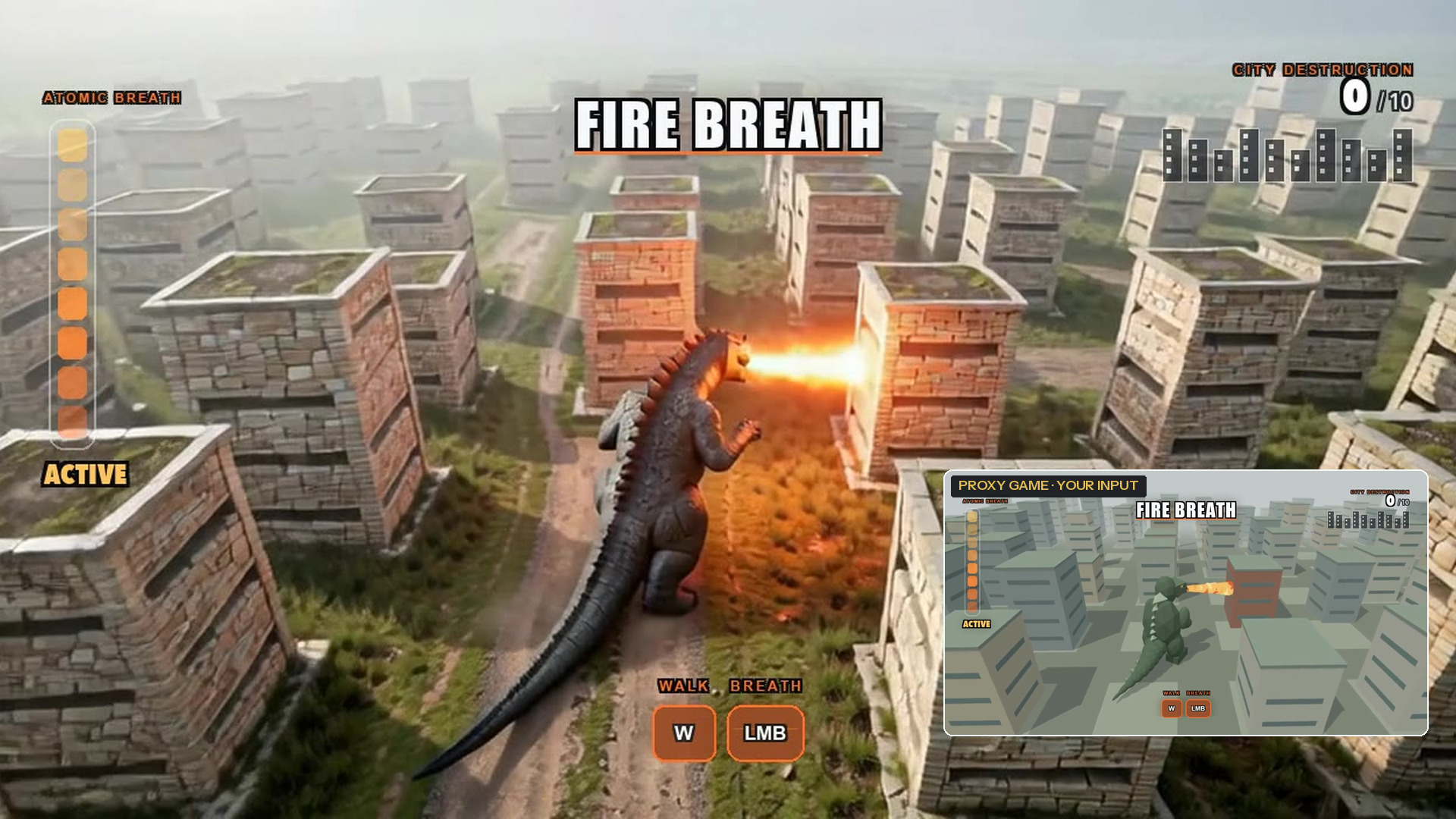}\includegraphics[width=\dimexpr\linewidth/3\relax]{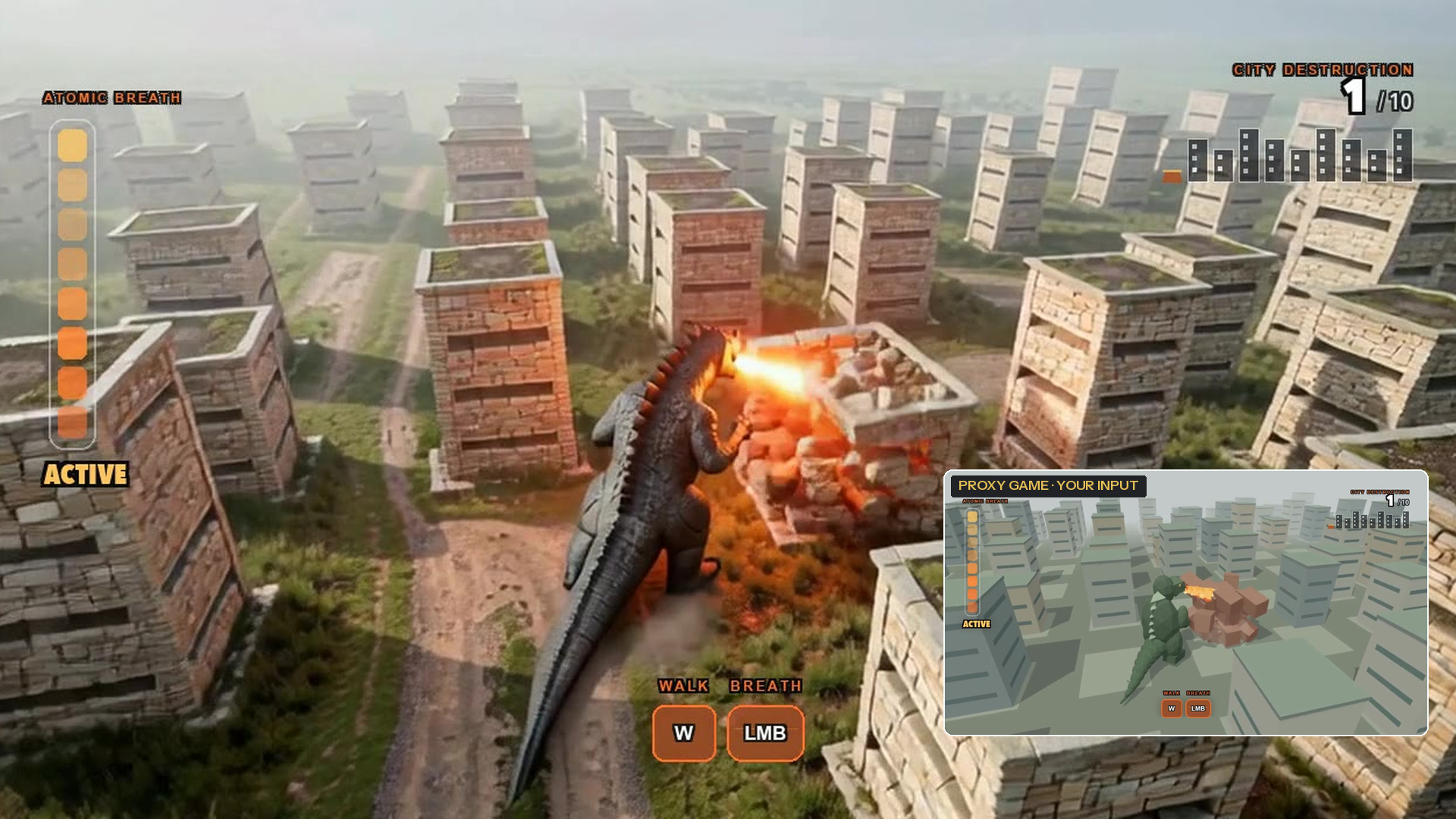}\includegraphics[width=\dimexpr\linewidth/3\relax]{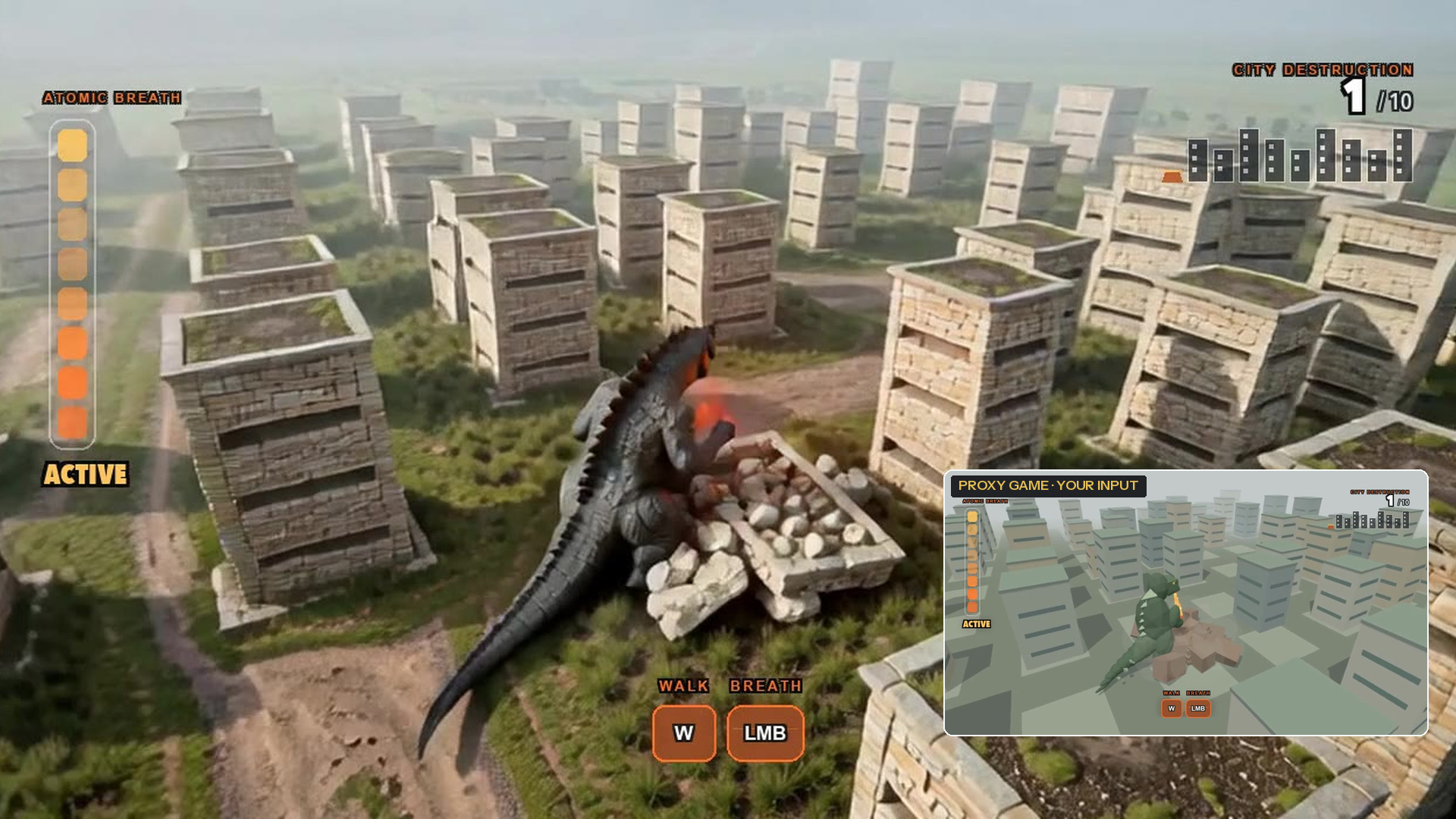}\par}
  \caption{\textbf{Real-time previews of games built by EdenGolem.} Each row shows three moments, from left to right, of one game during interactive play. The full frame is generated by EdenLive, the inset shows the graybox frame rendered by the game program, and the highlighted keys indicate the current player input. Top to bottom: a street fight, a Sokoban-style puzzle, and a    city-destruction game.}
  \label{fig:game-preview}
\end{figure}

\paragraph{Interactive previews with explicit game state.}
\cref{fig:game-preview} shows three interactive games built by EdenGolem, namely a street fight, a Sokoban-style puzzle, and a city-destruction game. Since the game state is maintained by the program rather than inferred from pixels, interaction outcomes strictly follow the game rules: in the street fight, a kick lowers the opponent's health from 100 to 83 only once the program registers the hit; in the puzzle, each push moves the crate exactly one tile and advances the move and push counters; and in the city-destruction game, a building collapses under the fire breath, which advances the destruction counter from 0 to 1 out of 10. Interface elements such as health bars, move counters, and destruction counters are rendered directly from the game state and overlaid on the generated video, and therefore remain exact and legible.

\begin{figure}[!htb]
  \centering
  \includegraphics[width=\linewidth]{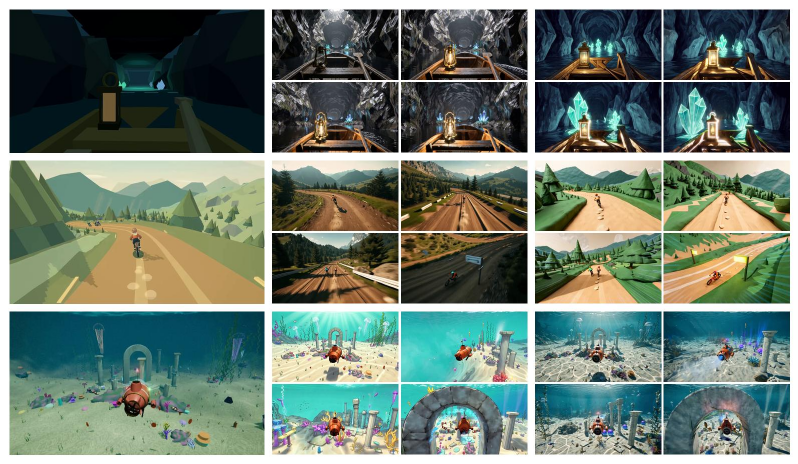}
  \caption{\textbf{Games under different target appearances.} Each row shows the initial reference frame (left) and generated frames at matching times under two appearance conditions (middle and right), using the same reference video. Game inputs in the second and third rows come from \href{https://github.com/Imirushik/sunbreak-downhill-3D-game}{SUNBREAK by Imirushik} and \href{https://github.com/vasu-devs/FishSlop_Opus5.5}{Fishslop by vasu-devs}, respectively.}
  \label{fig:game-first-frame}
\end{figure}

\paragraph{Appearance control via the target first frame.}
A single game can be rendered in different visual styles without changing its code (\cref{fig:game-first-frame}). The target first frame defines the desired appearance while preserving the spatial layout of the initial reference frame.

In summary, EdenLive renders games in real time, whether they are built by EdenGolem or taken from existing projects, and varies their appearance without modifying the game program. The following subsections extend the same interface to applications beyond games.

\begin{figure}[p]
  \centering
  \includegraphics[width=\linewidth]{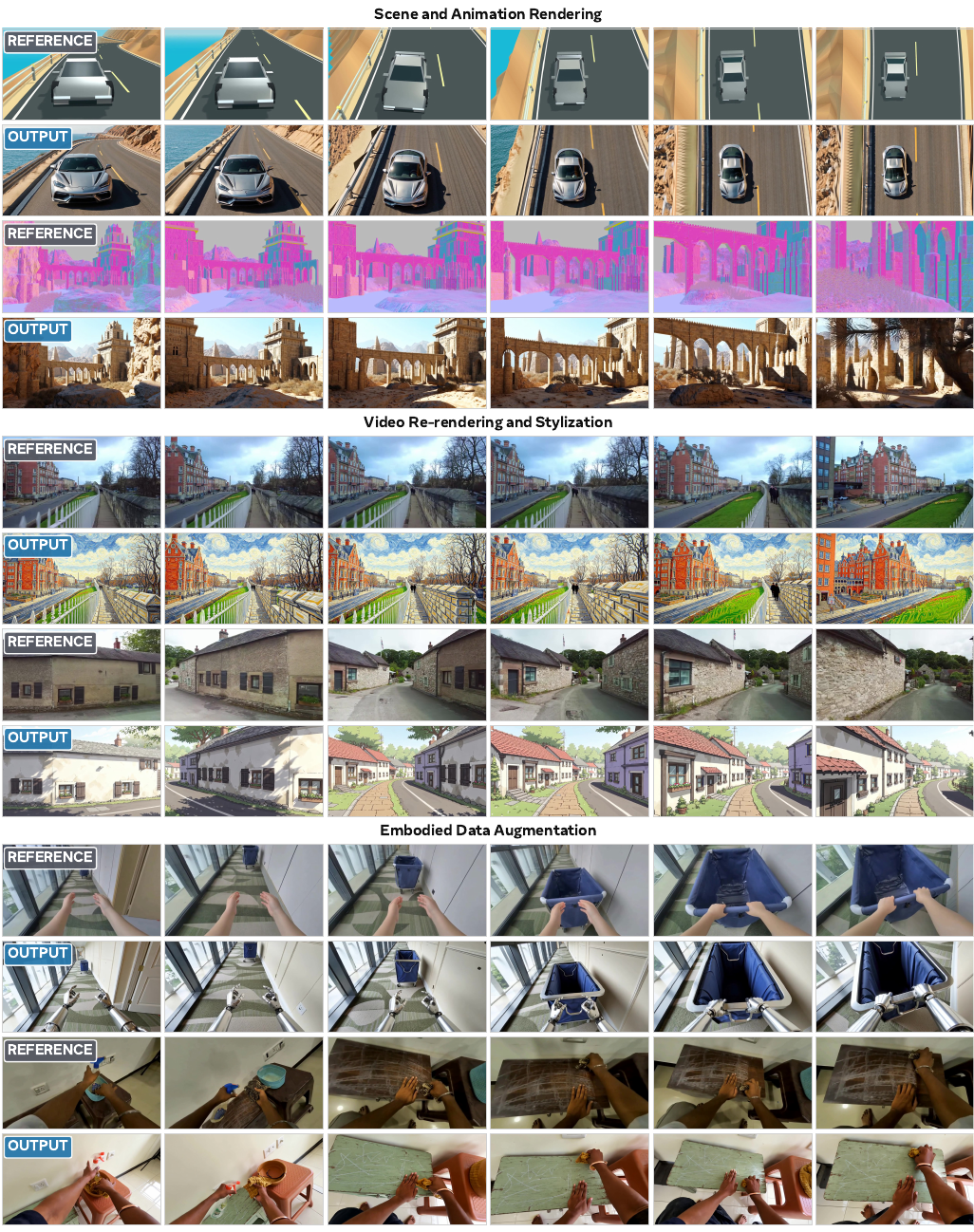}
  \caption{Application gallery. Each group pairs a reference stream with its
  generated output for scene and animation rendering, video re-rendering and
  stylization, or embodied data augmentation.}
  \label{fig:application-gallery}
\end{figure}

\subsection{Appearance Exploration for Scenes and Animations}
\label{sec:appearance-exploration}

EdenLive supports exploration of different visual appearances for the same
scene or animation. References can come from agent-built blockouts,
artist-authored coarse animations, or normal-map videos rendered from detailed
geometry (\cref{fig:application-gallery}). These inputs provide scene structure
and motion, while the target first frame and text prompt specify the desired
appearance. Keeping the reference fixed allows users to explore materials,
lighting, and color palettes without modifying the underlying scene or animation.

\subsection{Video Re-rendering and Stylization}
\label{sec:video-rerendering}
EdenLive can re-render recorded videos or live camera streams without requiring
a scene graph or corresponding 3D assets (\cref{fig:application-gallery}). The target first frame and text prompt
specify a new appearance, such as cartoon or pixel art, while the reference video
supplies the underlying actions and camera motion.

\subsection{Embodied Data Augmentation}
\label{sec:embodied-data-aug}
EdenLive supports visual data augmentation for embodied tasks by varying the
appearance of an interaction while retaining its motion and scene layout
(\cref{fig:application-gallery}).
For human egocentric videos, the target first frame and text prompt can specify
a robot gripper in place of the human hand~\citep{jeong2026huro}, a different
manipulated object, or changes to object color and material. These transformations
provide visual variants of an existing demonstration without requiring the
interaction to be recorded again.

\section{Limitations and Future Work}
\label{sec:limitations}

EdenLive leaves the mapping between reference objects and their intended identities implicit; explicit object associations could improve control over which entity each proxy represents. Its bounded temporal cache also lacks a dedicated memory for fine appearance details, motivating retrieval of object- or scene-specific visual evidence after extended occlusion or scene revisiting. Finally, the encoder provides a single learned representation without explicit control over which levels of reference detail to preserve. Learning multi-level coarse--fine features could allow users to adjust control strength and granularity, balancing reference fidelity with freedom for visual refinement.


\section{Conclusion}
\label{sec:conclusion}

We have presented EdenLive, a real-time generative renderer that treats the
reference video as the interface between an interactive program and neural
visual synthesis: the upstream program executes the rules and maintains the
world state, whereas EdenLive renders the resulting reference video, guided by
a target first frame and a text prompt, into detailed frames.
A fine-tuned vision encoder that maps heterogeneous references into a shared
feature space, together with a distilled chunkwise autoregressive generator
served in a pipelined system, makes this division practical under real-time
constraints.
Through their visual references, diverse upstream sources, ranging from
graybox game engines to camera recordings, can drive the same renderer, so
that a single interface supports agent-built game previews, appearance
exploration, video re-rendering, and embodied data augmentation without
application-specific designs.
We hope that this work encourages viewing the visual reference as a general
interface to generative rendering, through which existing engines, tools, and
recordings can be connected to neural renderers, and that decoupling state
from rendering offers a practical path toward interactive worlds whose logic
remains exact and inspectable in code while their appearance is synthesized by
generative models.

\section{Authors}
\label{sec:authors}

\subsection{Core Contributors}
\label{sec:core-contributors}

Zehuan Huang,
Tian-Xing Xu,
Chunli Peng,
Cheng Zhang,
Zeyi Zheng,
Yifei Song,
Zekai Gu,
Zhipeng Yu,
Peng Wang,
Yan-Pei Cao.

\subsection{Contributors}
\label{sec:contributors}
Yige Chen,
Xinyang Li,
Ze Yuan,
Xiaoyu Zhao.
\section*{Acknowledgments}

We thank Yuan-Chen Guo, Yumeng Li, Hanxiao Wang, Dongyu Chen, Yang-Tian Sun, and Ding Liang for their valuable discussions and suggestions.
We thank Shiqiao Gu, Yang Yong, and Ruihao Gong from LightX2V for their support in optimizing inference on the RTX 5090.

\bibliographystyle{plainnat}
\bibliography{references}

\end{document}